%% file: main.tex
\documentclass[8.5pt,twoside,twocolumn]{article}
\usepackage[super,sort&compress,comma]{natbib}
\usepackage{balance}

\usepackage{titlesec}
\usepackage{graphicx}
\usepackage[format=plain,justification=raggedright,singlelinecheck=false,font=small,labelfont=bf,labelsep=space]{caption}
\usepackage{fancyhdr}
\usepackage{amsmath,amssymb,bm}
\usepackage{booktabs}
\usepackage{multirow}
\usepackage{longtable}
\usepackage{xcolor}
\usepackage{hyperref}
\usepackage{subcaption}
\usepackage{xspace}
\usepackage{enumitem}
\setlist{nosep}
\usepackage{tikz}
\usetikzlibrary{positioning,arrows.meta,shapes.geometric,calc,backgrounds,fit}
\usepackage{algorithm}
\usepackage{algpseudocode}
\usepackage{listings}
\lstdefinestyle{jsonstyle}{
    basicstyle=\ttfamily\footnotesize,
    backgroundcolor=\color{black!4},
    frame=single,
    framerule=0.4pt,
    rulecolor=\color{black!30},
    breaklines=true,
    breakatwhitespace=false,
    columns=fullflexible,
    showstringspaces=false,
    captionpos=b,
    aboveskip=6pt,
    belowskip=6pt,
}

\newcommand{\LSK}{\textsc{LSK}}
\newcommand{\LGA}{\textsc{LGA}}

\newcommand{\LGBO}{\textsc{Literature-BO}}
\newcommand{\BoChem}{\textsc{BoChemian}\xspace}
\newcommand{\nlld}{\mathrm{NeglogLD}_{50}}
\newcommand{\negdg}{-\Delta G_{\mathrm{hyd}}}
\newcommand{\logp}{\log_{10}P_{\mathrm{CO_2}}}

\makeatletter
\renewcommand\@makefntext[1]{%
\noindent\makebox[0pt][r]{\@thefnmark\,}#1}
\makeatother

\titleformat*{\section}{\large\bfseries}
\titleformat*{\subsection}{\normalsize\bfseries}
\titleformat*{\subsubsection}{\normalsize\bfseries}
\begin{document}

\twocolumn[
  \begin{@twocolumnfalse}
\noindent\LARGE{\textbf{Literature-Grounded Bayesian Optimisation for Sample-Efficient Molecular and Materials Discovery}}
\vspace{0.6cm}

\noindent\large{\textbf{Onur Boyar,$^{\ast a}$ Lisa Hamada$^{a}$ and Seiji Takeda$^{a}$}}\vspace{0.5cm}

\noindent\normalsize{Bayesian optimisation (BO) can find better molecules and materials from
fewer costly experiments, but it ignores what decades of chemical
literature already know about which molecular features drive a target
property. We propose \emph{Literature-Grounded Bayesian optimisation}
(\LGBO), which channels that published knowledge into the optimisation
loop: a retrieval-augmented LLM mines a corpus for verified claims about
which interpretable descriptors drive the target, and those claims reshape
the GP kernel and---through a partition of the candidates whose influence the
labelled data alone switch on---steer the acquisition rule along the
descriptors the literature flags. Across three scarce,
expensive-to-label domains (PFAS acute toxicity, polymer membrane CO$_2$
permeability, and FreeSolv hydration free energy) and three local LLMs
(Mistral-7B-Instruct, Llama-3.1-8B, Qwen2.5-3B), \LGBO{} reaches the
highest top-found property value on most of the benchmarks --- clearly on the
two where the fingerprint surrogate is signal-starved, and level with plain BO
on the third, where every GP-based method already sits at the pool optimum. This holds under a
strict scarcity constraint that prior LLM-in-BO methods break: obtaining
one measured label can take days or weeks, yet existing approaches lean on
many oracle queries or long in-context histories---exactly the resource
that is unavailable when labels are scarce. \LGBO{}'s LLM never spends an
oracle query; it acts only inside the surrogate and acquisition rule, so
\LGBO{} keeps exactly the label budget of plain BO. Controlled ablations
indicate that knowledge in the surrogate and in the acquisition rule is
complementary: literature-guided acquisition helps on the literature-shaped
kernel, not on a generic one. Every claim is kept
faithful to a citable passage, so the domain knowledge that enters the
loop is grounded and verifiable.}
 \end{@twocolumnfalse} \vspace{0.6cm}
  ]

\footnotetext{\textit{$^{a}$~IBM Research. E-mail: Onur.Boyar@ibm.com; Lisa.Hamada@ibm.com; SEIJITKD@jp.ibm.com}}

\section{Introduction}\label{sec:intro}

Discovery in chemistry and materials science is repeatedly bottlenecked
by the same constraint: a single measured label is slow and costly to
obtain, only a small fraction of the relevant chemical space has ever
been measured, and the decision that matters is not which model to fit
on a fixed dataset but which candidate to label \emph{next}, given
everything labelled so far. Sample efficiency is therefore not a
convenience but the binding constraint.

Bayesian optimisation (BO)~\citep{shahriari2016taking} is the principled
response: it places a probabilistic surrogate over the candidate pool
and uses an acquisition rule to choose the next compound to label. The
standard chemistry-BO surrogate is a Gaussian process (GP) with a
structural-similarity kernel. Its
weak point is exactly the regime that matters: with only a few dozen
labels the GP has little signal to learn from, and a similarity kernel,
though broadly applicable, encodes no notion of \emph{which} structural
features actually drive the target property. Yet a working chemist would
not choose the next experiment from the labelled data alone --- they
draw on decades of structure--property literature that says which
descriptors matter and in which direction (such as C--F chain length raises PFAS
half-life; polar surface area raises solvation free energy etc.). A standard
BO loop cannot absorb this knowledge, and injecting it into a low-data GP
has remained an open problem.

Large language models (LLMs) can in principle turn this literature into a
machine-readable signal, and a growing body of work places them in the BO
loop as candidate
proposers~\citep{ramos2023bayesian,kristiadi2024sober}, acquisition
re-rankers~\citep{liu2024llm}, or end-to-end
optimisers~\citep{cisse2024large}. Two shortcomings make these approaches
ill-suited to the scarce-label regime. First, they are
\emph{sample-inefficient}: the most capable approaches among them presume many oracle
evaluations, a large serialised history, or a label-spending warm-start
--- the very resource that is missing when labels are scarce. Second,
they let the LLM run free of any external corpus, so it can fabricate
plausible chemistry, and they have not been shown to be effective across
chemically distinct domains. 

\begin{figure*}[t]
\centering
\begin{tikzpicture}[
  font=\footnotesize,
  every node/.style={align=center, inner sep=4pt},
  corpus/.style  = {cylinder, shape border rotate=90, aspect=0.25,
                    draw=blue!50!black, fill=blue!8, thick,
                    minimum height=10mm, minimum width=24mm, inner sep=2pt},
  data/.style    = {rectangle, rounded corners=2pt, draw=blue!50!black,
                    fill=blue!8, thick, minimum height=9mm,
                    minimum width=26mm},
  llm/.style     = {rectangle, rounded corners=2pt, draw=orange!70!black,
                    fill=orange!12, thick, minimum height=9mm,
                    minimum width=34mm},
  comp/.style    = {rectangle, rounded corners=2pt, draw=red!60!black,
                    fill=red!8, very thick, minimum height=12mm,
                    minimum width=36mm},
  bo/.style      = {rectangle, rounded corners=2pt, draw=green!50!black,
                    fill=green!8, thick, minimum height=10mm,
                    minimum width=42mm},
  lgbo/.style    = {rectangle, rounded corners=4pt, draw=red!60!black,
                    dashed, very thick, fill=red!3},
  arr/.style     = {-{Latex[length=2mm]}, thick, draw=black!60},
  feedback/.style= {-{Latex[length=1.6mm]}, semithick, draw=red!60!black, dashed},
]

\node[corpus] (corpus) at (0,0) {Literature\\corpus};
\node[llm] (llm) at (4.0,0) {RAG + LLM extraction\\(quote-grounded,\\adversarially verified)};
\node[data] (claims) at (8.4,0) {Verified\\claims $\mathcal{C}_t$};

\draw[arr] (corpus.east) -- (llm.west);
\draw[arr] (llm.east)    -- (claims.west);

\node[comp] (lsk) at (4.4,-2.6) {\textbf{\LSK}\\Literature-Shaped\\Kernel};
\node[comp] (lga) at (10.4,-2.6) {\textbf{\LGA}\\Literature-Grounded\\Acquisition};

\draw[arr] (claims.south) |- ($(lsk.north)+(0,3mm)$) -- (lsk.north);
\draw[arr] (claims.south) |- ($(lga.north)+(0,3mm)$) -- (lga.north);

\begin{scope}[on background layer]
  \node[lgbo, fit=(lsk)(lga), inner sep=7mm] (lgbo) {};
\end{scope}
\node[anchor=north west, font=\footnotesize\bfseries, text=red!60!black]
  at ($(lgbo.north west)+(2mm,-1.5mm)$) {\LGBO};

\node[bo] (bo) at (7.4,-6.2) {BO loop\\(GP + batch acquisition)};
\draw[arr] (lsk.south) |- (bo.west);
\draw[arr] (lga.south) |- (bo.east);

\node[data] (pool) at (1.0,-6.2) {Candidate\\pool $\mathcal{X}$};
\node[data] (next) at (13.8,-6.2) {Next batch\\$\to$ oracle label};
\draw[arr] (pool.east) -- (bo.west);
\draw[arr] (bo.east)   -- (next.west);

\draw[feedback] (next.north) |- ($(lga.east)+(8mm,0)$) -- (lga.east);
\node[font=\scriptsize, align=left, anchor=west]
  at ($(lga.east)+(11mm,-9mm)$) {labels update\\claims (round $t+1$)};

\end{tikzpicture}
\caption{Closed-loop architecture of the proposed framework. Each BO
round, an LLM mines a literature corpus via retrieval-augmented
generation and emits a small set of axis-scoped chemical claims that
have been quote-grounded and adversarially verified. These claims
drive two parallel components that together constitute \LGBO{} (dashed
red box): \LSK{} reshapes the GP's similarity geometry, and \LGA{}
reshapes the BO decision rule by adding a claim-consistency term to the
acquisition score. After each batch is labelled, the revealed labels are
folded into the labelled set and the loop repeats (red dashed
feedback). The retrieval and verification infrastructure that produces
the claim set is described in \S\ref{sec:literature-pipeline}.}
\label{fig:framework}
\end{figure*}
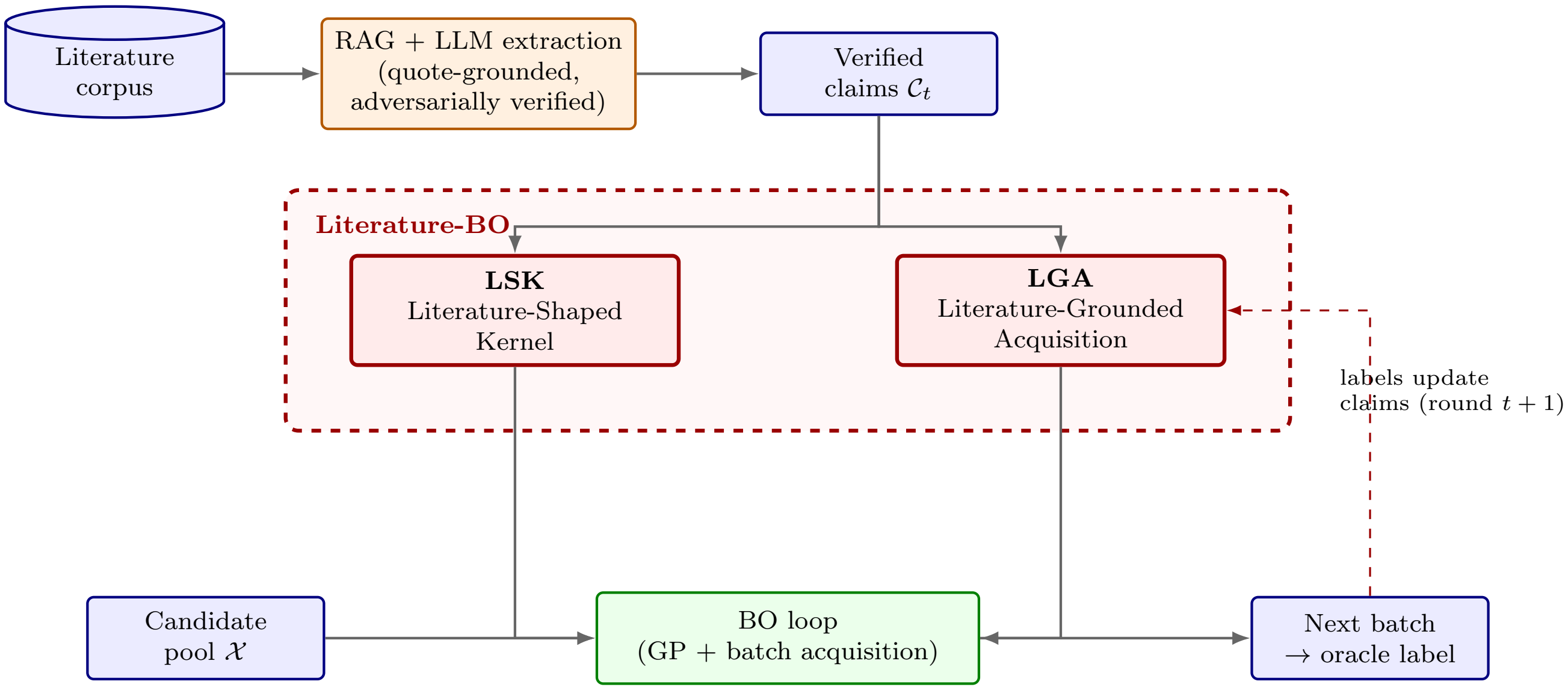

This paper proposes \emph{Literature-Grounded Bayesian optimisation}
(\LGBO), a framework whose goal is to connect the BO loop to a chemist's
domain expertise through verified literature (Figure~\ref{fig:framework}).
Each BO round, a \emph{retrieval-augmented} LLM reads a literature corpus
and extracts short, structured claims about which of a small set of
interpretable descriptors drive the target property and in which direction. Retrieval
(RAG) is what keeps these claims trustworthy: each is grounded in a
citable passage and checked by a verifier, so hallucinated chemistry is
filtered out before it reaches the loop. The surviving claims then enter
BO at two points: the \emph{literature-shaped kernel} (\LSK) reshapes
what the GP considers similar, and the \emph{literature-grounded
acquisition} rule (\LGA) reshapes which candidate the loop picks, but only
where the labelled data agree with the literature. Because the LLM only
reshapes the surrogate and acquisition rule from labels already in hand ---
it never proposes, scores, or labels a candidate --- \LGBO{} inherits the
label budget of plain BO, a point we make precise in
\S\ref{sec:setup-method}.

We evaluate on three domains chosen so that each label is genuinely
expensive and the chemistry is deliberately varied: PFAS acute
toxicity~\citep{feinstein2021ai4pfas}, polymer membrane CO$_2$
permeability~\citep{phan2024polyverse,kuenneth2023polybert}, and FreeSolv
small-molecule hydration free energy~\citep{mobley2014freesolv}. Under a
single low-data setup with no per-domain re-tuning, and across three local
LLMs served via Ollama, \LGBO{} reaches the highest top-found property
value on most of the benchmarks (\S\ref{sec:results-main}): the gain is
statistically supported on the two descriptor-poor benchmarks, while on the
saturated polymer pool it finishes level with plain BO rather than ahead of
it. Our contributions
are:
\begin{itemize}
\item \textbf{A framework that grounds BO in verified literature.} \LGBO{}
turns qualitative structure--property knowledge into structured claims and
feeds them into the GP kernel (\LSK) and the acquisition rule
(\LGA) (\S\ref{sec:claim-schema}--\ref{sec:lga}). Quote-grounding and
adversarial verification serve \emph{provenance}: every claim that enters the
loop is anchored to a verbatim corpus passage and screened against disjoint
evidence, so the injected knowledge is auditable and guarded against fabricated
chemistry. We show this grounding costs no additional oracle labels and does
not measurably reduce optimisation performance (\S\ref{sec:ablations}) ---
though it does add retrieval and LLM-inference compute --- rather than claiming
it as a performance driver.
\item \textbf{Sample-efficient by design.} The LLM never spends an oracle
query, needs no warm-start, and keeps no growing history, so \LGBO{} runs
under the same label budget as plain BO --- unlike prior LLM-in-BO methods
(\S\ref{sec:setup-method}, \S\ref{sec:lsk}--\ref{sec:lga}).
\item \textbf{A fully automated closed loop.} \LGBO{} works both with an
expert-fixed descriptor set and with descriptors the same in-loop LLM
selects from a fixed registry, so the whole pipeline runs end to end without
a human --- at no cost to performance, and a net gain for one model
(\S\ref{sec:closed-loop-descriptors}).
\item \textbf{A controlled study of how knowledge should enter the loop.}
A BO loop can absorb prior knowledge in two places: the surrogate, which
decides what the model treats as similar, and the acquisition rule, which
decides what to measure next. Whether the two act as independent sources of
improvement or depend on each other determines how literature should be
integrated, so we treat it as a scientific question rather than a design
detail. Through matched kernel and acquisition configurations, we separate
the effects of descriptor augmentation, literature-derived descriptor
weighting and literature-guided acquisition, and test their interaction
directly (\S\ref{sec:ablations}). The results suggest that the mechanisms
interact beneficially --- the acquisition guidance helps once the
literature-shaped kernel is in place, not on a generic kernel --- rather than
acting solely as independent sources of improvement; statistical support
for the interaction varies across the three LLMs.
\item \textbf{Effective across chemically distinct domains.} \LGBO{}
reaches the highest top-found value on most of the benchmarks --- on the two
descriptor-poor ones the gain is paired-significant under the stronger LLMs,
and on the saturated polymer pool it matches plain BO with the tightest final
distribution --- demonstrating its effectiveness across areas central to
materials science.
\end{itemize}

\section{Related work}\label{sec:related}

Gaussian-process BO with chemistry-aware kernels is the dominant
paradigm for molecular optimisation. Common choices include the
Tanimoto kernel on Morgan
fingerprints~\citep{griffiths2020constrained,thawani2020molecular,rogers2010extended},
graph kernels~\citep{tripp2021variational}, descriptor-space
kernels~\citep{korovina2020chembo}, and kernels over the learned latent
representations of deep generative models, as used in latent-space
Bayesian optimisation
(LSBO)~\citep{gomezbombarelli2018automatic,tripp2021variational,maus2022local,boyar2024lca,boyar2024clasmo,boyar2024crystal,boyar2025llmfusion}.
Work on task-matched representations shows that picking the right kernel
matters more than the acquisition
rule~\citep{moss2020boss,phan2024polyverse}, which motivates our focus
on the kernel.

LLMs have been employed for structure proposal in materials
discovery~\citep{merchant2023scaling}, for hypothesis generation in
chemistry~\citep{boiko2023autonomous}, and as components of agentic
laboratory pipelines~\citep{bran2024chemcrow}. Most of this prior work
uses LLMs as black-box generators or critics whose outputs enter the
loop as free-form text.

A growing literature explores LLMs in the BO loop.
Table~\ref{tab:relwork} lays out the representative methods by the LLM's
role, where it enters the loop, and whether its output is verified; we
summarise them only briefly here and then focus on what they lack in the
scarce-label regime. They span a spectrum of how much they trust the LLM:
Ramos \emph{et al.}~\citep{ramos2023bayesian} use it as a candidate
proposer alongside a surrogate; Liu \emph{et al.}~\citep{liu2024llm} keep
the GP and use the LLM to re-rank its acquisition shortlist; and Ciss{\'e}
\emph{et al.}~\citep{cisse2024large} discard the surrogate entirely,
letting the LLM propose the next compound directly from the serialised
history. Ciss{\'e} \emph{et al.} note that this last, unaugmented route is
highly sensitive to prompt and to the LLM's parametric knowledge and
degrades on out-of-distribution pools, and Kristiadi
\emph{et al.}~\citep{kristiadi2024sober} confirm that LLM-as-optimiser
results rarely transfer across benchmark--prompt pairs.

Two shortcomings, visible across the table, make these methods struggle
where sample efficiency is crucial. First, the strongest,
such as \textsc{LLAMBO}~\citep{liu2024llm}, presume a label-spending
warm-start and a growing in-context history --- the very budget that is
absent when a label is a multi-day assay. Second, the ``Verification''
column is empty for almost every row: none grounds the LLM in an external
corpus, so a free-running model can fabricate plausible chemistry that
corrupts every subsequent acquisition. From Liu \emph{et al.} we therefore
borrow only the budget-neutral \emph{re-ranker} as a baseline, dropping
its warm-start and LLM surrogate: the LLM re-orders our GP+UCB shortlist,
so it spends no extra labels (\S\ref{sec:results-main}).

A different line of work uses the LLM not in the decision loop but as a
frozen \emph{featuriser}: the SMILES string is embedded with a language
model, and a standard GP runs on those embeddings instead of a fingerprint
kernel~\citep{rankovic2023bochemian,nguyen2024predicting}. \BoChem~\citep{rankovic2023bochemian}
is the representative example, which we use as a baseline.
These methods change \emph{what} the GP sees --- the input
representation. We do the opposite: we keep the fingerprint
representation fixed and instead use the LLM to say \emph{which} features
matter, feeding its directional claims into the kernel and the
acquisition rule. Because the two ask different questions about where an
LLM helps, we run \BoChem{} as a baseline on all three benchmarks (\S\ref{sec:results-main}). 

\begin{table*}[t]
\centering
\caption{Comparison with representative LLM-augmented BO methods. Our
method differs by integrating LLM-extracted structured claims at the
GP kernel \emph{and} the acquisition function, with explicit
quote-grounding retrieval and an empirical trust multiplier.}
\label{tab:relwork}
\small
\resizebox{\textwidth}{!}{%
\begin{tabular}{@{}llll@{}}
\toprule
Method & LLM role & Integration point & Verification \\
\midrule
Ramos et al.~\citep{ramos2023bayesian} & candidate proposer & acquisition (in-context ranking) & none \\
\textsc{LLAMBO}~\citep{liu2024llm} (full) & surrogate + sampler + warm-start & end-to-end (query-hungry) & none \\
Liu et al.~\citep{liu2024llm} (re-ranker, ours) & acquisition enhancer & acquisition (re-ranking) & implicit \\
Ciss{\'e} et al.~\citep{cisse2024large} & black-box optimiser & full BO loop & none \\
\BoChem~\citep{rankovic2023bochemian} & frozen featuriser & GP representation (embeddings) & none \\
Kristiadi et al.~\citep{kristiadi2024sober} & critique of LLM-as-optimiser & various & --- \\
\textbf{This work} & \textbf{claim extractor} & \textbf{GP kernel + acquisition + gate} & \textbf{quote-grounding + adversarial} \\
\bottomrule
\end{tabular}%
}
\end{table*}

\section{Prerequisites and problem setting}\label{sec:problem}

This section gives the background the rest of the paper builds on
--- pool-based Bayesian optimisation and the Tanimoto kernel that
is its standard chemistry instantiation (\S\ref{sec:prereq-bo}),
and retrieval-augmented generation, the mechanism by which our
literature signal is produced (\S\ref{sec:prereq-rag}) --- and then
states the shared optimisation problem and BO setup used across all
experiments, together with the three benchmark datasets and their
descriptor sets (\S\ref{sec:problem-bo}). %

\subsection{Pool-based Bayesian optimisation and the Tanimoto kernel}
\label{sec:prereq-bo}

BO~\citep{shahriari2016taking} optimises an
expensive black-box $y:\mathcal{X}\to\mathbb{R}$ in as few evaluations
as possible. In the \emph{pool-based} setting relevant here, the search
space is a fixed finite set $\mathcal{X}=\{x_1,\dots,x_N\}$ (molecules);
each round the optimiser selects candidates, reveals their labels via a
costly oracle, and folds them into a growing labelled set
$\mathcal{D}_t$. A \emph{probabilistic surrogate} --- a Gaussian process
(GP) --- is fit to $\mathcal{D}_t$ and returns a posterior mean
$\mu_t(x)$ and standard deviation $\sigma_t(x)$ per candidate; an
\emph{acquisition function} scores candidates from $(\mu_t,\sigma_t)$,
trading exploitation against exploration, the standard choices being
the upper-confidence bound
$\alpha_\mathrm{UCB}(x)=\mu_t(x)+\kappa_\mathrm{UCB}\,\sigma_t(x)$ and
expected improvement (EI)~\citep{srinivas2010gaussian}. The maximisers
are labelled next and the loop repeats; a batch of $K>1$ is drawn from a
single-point rule by the Kriging-Believer
heuristic~\citep{ginsbourger2010kriging}, which imputes the GP mean as
each provisional label and re-scores.

The GP's behaviour is governed by its \emph{kernel} $k(x,x')$, the
believed similarity between two candidates. In molecular BO the dominant
choice is the \emph{Tanimoto kernel} on Morgan
fingerprints~\citep{rogers2010extended,bajusz2015tanimoto}: a fingerprint
$\phi(x)\in\{0,1\}^{L}$ hashes the circular substructures of a molecule
into an $L$-bit vector ($L=1024$, radius $2$), and the Tanimoto (Jaccard)
coefficient
\begin{equation}
  k_\mathrm{Tan}(\phi,\phi') =
  \frac{\langle\phi,\phi'\rangle}
       {\lVert\phi\rVert^2 + \lVert\phi'\rVert^2 - \langle\phi,\phi'\rangle}
  \label{eq:tanimoto}
\end{equation}
is a positive-semi-definite kernel measuring the shared-substructure
fraction. Its strength is generality --- any SMILES, no hand-chosen
descriptors --- but that same generality is its inductive-bias limit:
treating all substructure overlap symmetrically, it captures \emph{how
much} two molecules resemble each other, not \emph{which} features drive
the target. We keep it for the global similarity it captures well and
supply the missing feature-relevance signal from the literature.

\subsection{Retrieval-augmented generation}\label{sec:prereq-rag}

The literature signal this paper injects into the BO loop is produced
by a retrieval-augmented LLM. A large language model on its own answers
from frozen parametric memory, which makes it prone to fabricating
plausible but unsupported statements (``hallucination'') and unable to
cite a source. \emph{Retrieval-augmented generation}
(RAG)~\citep{lewis2020retrieval} grounds the output in an external
corpus at inference time: the corpus is split into short passages
(``chunks'') and indexed; given a query, a \emph{retriever} returns the
most relevant chunks and places them in the prompt, so the model answers
\emph{from the retrieved evidence} rather than from memory. Grounding is
what makes the output auditable --- each statement traces to a quotable
source. This is what makes a corpus valuable in the low-budget regime:
even where measured data are scarce, the literature already records a
large body of qualitative structure--property knowledge that current BO
methodologies have no mechanism to consume. 

\subsection{Optimisation problem and shared BO setup}\label{sec:problem-bo}

We attack three discrete-pool optimisation problems --- PFAS acute
toxicity (\S\ref{sec:bench-pfas}), polymer membrane CO$_2$ permeability
(\S\ref{sec:bench-polymer}), and FreeSolv hydration free energy
(\S\ref{sec:bench-freesolv}). In each, the optimiser seeks the maximum of
a target $y$ over a fixed pool $\mathcal{X}$ of several hundred molecules,
accessed sequentially through a noiseless oracle that returns the
tabulated label for any requested $x\in\mathcal{X}$, under a budget far
smaller than the pool size. All three configurations share the same GP
surrogate, loop, and budget, and differ only in how the LLM's literature
claims flow into the BO update --- including, as a no-prior reference, the
\textsc{off} baseline that ignores them entirely. The concrete schedule,
seeds, and mode list are in \S\ref{sec:modes}.

Because the three benchmarks share this setup, we describe them together
here. They were chosen because all three are \emph{data-scarce} and
\emph{expensive to label}, as it is common in material science, and
because their chemistry is deliberately varied. For each benchmark dataset we explain 
their source, the target property, and why a single new label is costly.

\subsubsection{PFAS acute toxicity}\label{sec:bench-pfas}

A single label here corresponds to a mammalian \emph{in vivo} oral LD$_{50}$ assay, 
which can require several days to complete and relies on animal experiments that 
are increasingly restricted. Consequently, publicly available datasets contain 
measurements for only a few hundred compounds, compared with the tens of thousands 
of known and putative PFAS.
We optimise an acute oral toxicity proxy on a fixed pool drawn from the
PFAS subset of \textsc{ldtoxdb}, the curated rat-oral-LD$_{50}$
collection, known as AI4PFAS\citep{feinstein2021ai4pfas}. After removing instances 
with missing values, we obtained a dataset of $\mathbf{499}$ compounds spanning 
long-chain perfluorinated compounds, short-chain replacements, CF$_3$-substituted 
small molecules, and fluorinated organic compounds. The target property is
\begin{equation}
\nlld(x) = -\log_{10}\!\left(\frac{\mathrm{LD}_{50}(x)}{1\ \text{mol/kg}}\right),
\end{equation}
Because a lower $\mathrm{LD}_{50}$ denotes a smaller lethal dose and hence
\emph{greater} acute toxicity, higher $\nlld$ corresponds to \emph{more}
acutely toxic compounds. The distribution is right-skewed
($\mathbb{E}[\nlld]=3.014$, range $0.984$--$7.118$, $\sigma_y\approx1.20$)
with a thin high-toxicity tail, making top-$K$ identification discriminating.
We deliberately pose the benchmark as a \emph{maximisation} problem ---
identifying the compounds at the high-toxicity end of the pool under a tight
evaluation budget --- because this mirrors \emph{hazard-based prioritisation}:
with tens of thousands of known and putative PFAS and experimental toxicity
data for only a few hundred, efficiently flagging the compounds most likely to
be acutely hazardous is what directs scarce toxicological testing,
environmental monitoring, and remediation effort toward the right substances.
The benchmark thus measures how well a method concentrates a limited evaluation
budget on the most hazardous tail of a large, largely-untested chemical
space.\footnote{We emphasise that acute mammalian oral toxicity is only one
dimension of chemical hazard and does not by itself establish environmental
risk, persistence, bioaccumulation, or ecological impact.}

\subsubsection{Polymer membrane CO$_2$ permeability}\label{sec:bench-polymer}

A membrane is a thin dense polymer film through which gases permeate at
different rates; a good CO$_2$-separation membrane passes CO$_2$ much
faster than other gases, and its CO$_2$ permeability governs whether the
separation is viable at industrial scale.
Measuring that permeability needs multi-step synthesis, casting a
defect-free dense film, and a permeation-cell run --- days to weeks per
material. The scarcity shows in the data: the
polyVERSE corpus~\citep{phan2024polyverse,kuenneth2023polybert}
aggregates $7{,}826$ gas-transport records, but the
\emph{experimentally measured} CO$_2$-permeability slice --- effectively
the whole multi-decade experimental record for this property --- is only
$N=695$ polymers. We use that experimental slice alone, not polyVERSE's
data-fused simulated values.

We optimise $\logp(x)$, the base-10 CO$_2$ permeability in Barrer
(higher is better), over these $\mathbf{N = 695}$ polymers after
deduplication --- glassy and rubbery families (polyimides, polysulfones,
polyacetylenes, polymers of intrinsic microporosity, polycarbonates),
each a repeat-unit SMILES, spanning more than six orders of magnitude in
$P_\mathrm{CO_2}$.

\subsubsection{FreeSolv hydration free energy}\label{sec:bench-freesolv}

A hydration free energy is a genuine physical measurement of the
gas-to-aqueous transfer cost, from calorimetry and solubility- or
vapour-pressure-based determinations rather than a heuristic score, so
curated experimental values are correspondingly rare --- a few hundred
small molecules.
We optimise on the FreeSolv database of hydration free energies of small
neutral molecules~\citep{mobley2014freesolv}; after dropping empty
Morgan fingerprints, $\mathbf{N \approx 642}$ drug-like solutes remain.
The target $\negdg(x)$ is the negative hydration free energy in
kcal/mol, so higher is better-solvated (pool best $25.470$).

\section{Method}\label{sec:method}

This section explains \LGBO{} and its three components. We present them in
the order they are computed within a single BO round
(Figure~\ref{fig:framework}): the setup and descriptors the loop uses
(\S\ref{sec:setup-method}); the literature pipeline that produces the verified
claim set (\S\ref{sec:literature-pipeline}); the literature-shaped kernel
\LSK{} (\S\ref{sec:lsk}); and the literature-grounded acquisition rule \LGA{},
in which the literature selects a candidate partition and the labelled data
decide whether and how strongly it steers the picker
(\S\ref{sec:lga}). Algorithm~\ref{alg:method} at the close of \S\ref{sec:lga}
ties everything together as a single per-round procedure. %

\subsection{Setup and notation}\label{sec:setup-method}

\LGBO{} runs on the pool-based BO loop of \S\ref{sec:prereq-bo} --- the
finite pool $\mathcal{X}$, noiseless oracle, growing labelled set
$\mathcal{D}_t$, and size-$K$ Kriging-Believer batches --- and keeps the
Morgan fingerprint $\phi(x)$ and its Tanimoto kernel unchanged. What the
method adds is a \emph{second} representation alongside the fingerprint:
an interpretable descriptor vector $\mathbf{a}(x)\in\mathbb{R}^d$ drawn
from a per-benchmark list $\mathcal{A}=(a_1,\dots,a_d)$ of human-readable
structural features such as fluorine count or hydrogen-bond donor count.
This descriptor list is the framework's \emph{domain-knowledge
interface}: it is the shared vocabulary the LLM and the BO loop both speak
in, fixing which structural axes the surrogate, the acquisition rule, and
the literature pipeline are all allowed to reason about. The axes are
chosen not as the most predictive features but as the ones the relevant
literature most consistently invokes --- so the descriptor space coincides
with the space in which the corpus makes claims --- and each per-benchmark
list is authored by a domain expert who names the descriptors known to
drive the property. This expert-authored list is fixed once per benchmark,
before any BO round, and never searched over; it is our default throughout,
and on PFAS we additionally close this last loop by letting the in-loop LLM
select the axes itself from a fixed registry
(\S\ref{sec:closed-loop-descriptors}). Routing the
literature signal through such descriptors --- rather than raw fingerprint
bits or a learned embedding --- is what makes the pipeline groundable (a
verified claim can quote a passage about chain length, but none exists for
``Morgan fingerprint at a specific dimension''), auditable (each acquisition traces back through a
claim to a citable passage), and actionable (a claim induces a partition of the
candidates that \LGA{} can consume); the cost is that the literature can inform the loop only about
relationships expressible in the fixed list, a deliberate interpretable
bottleneck we discuss loosening in \S\ref{sec:discussion}. The six
descriptors for each of the three benchmarks, with their mechanistic
rationale and sources, are given in Table~\ref{tab:descriptors}. The literature
pipeline is run once per model across three local LLMs
(Mistral-7B-Instruct, Llama-3.1-8B, and Qwen2.5-3B), each deployed via
Ollama~\citep{ollama} and called at temperature $0.1$ throughout.

\begin{table}[t]
\centering
\small
\caption{The six-descriptor set $\mathcal{A}$ for each benchmark. All axes
are computable from the canonicalised SMILES (repeat-unit SMILES for the
polymer) with RDKit.}
\label{tab:descriptors}
\begin{tabular}{@{}p{0.13\linewidth} p{0.40\linewidth} p{0.38\linewidth}@{}}
\toprule
Benchmark & Descriptors ($d=6$) & Rationale (sources) \\
\midrule
PFAS acute toxicity
& \texttt{carbon\_count}, \texttt{fluorine\_count},
  \texttt{has\_carboxylic}, \texttt{has\_sulfonate},
  \texttt{is\_perfluorinated}, \texttt{is\_branched}
& Chain-length and fluorination axes dominate PFAS read-across of acute
  toxicity~\citep{feinstein2021ai4pfas,wang2017neverending}; head-group and
  perfluorination patterns are central to PFAS structure--property
  discussion~\citep{buck2011pfas}; branching captures short-chain
  replacements for the legacy long-chain compounds. \\
\addlinespace
Polymer CO$_2$ permeability
& \texttt{backbone\_aromatic\_frac}, \texttt{has\_imide},
  \texttt{bulky\_substituent\_count}, \texttt{n\_rotatable\_bonds},
  \texttt{fluorine\_count}, \texttt{polar\_heteroatom\_count}
& Structural determinants of fractional free volume, which drives the
  diffusivity term of the solution--diffusion
  picture~\citep{wijmans1995solution,robeson2008upper,park2017maximizing}:
  rigid aromatic backbones and imide linkages frustrate chain
  packing~\citep{budd2005pim}, bulky substituents and restricted rotation
  open free volume, and fluorine/polar heteroatoms tune the solubility
  contribution. \\
\addlinespace
FreeSolv hydration
& \texttt{clogp}, \texttt{tpsa}, \texttt{n\_hbond\_donors},
  \texttt{n\_hbond\_acceptors}, \texttt{n\_rotatable\_bonds},
  \texttt{has\_aromatic\_ring}
& A standard solvation set: lipophilicity and polar surface area balance
  nonpolar cavity-formation cost against polar solute--water interactions,
  donor/acceptor counts carry the strongest solvation-shell contributions,
  and flexibility and aromaticity modulate both. \\
\bottomrule
\end{tabular}
\end{table}

\subsection{Literature pipeline: retrieval, proposer, verifier}
\label{sec:literature-pipeline}

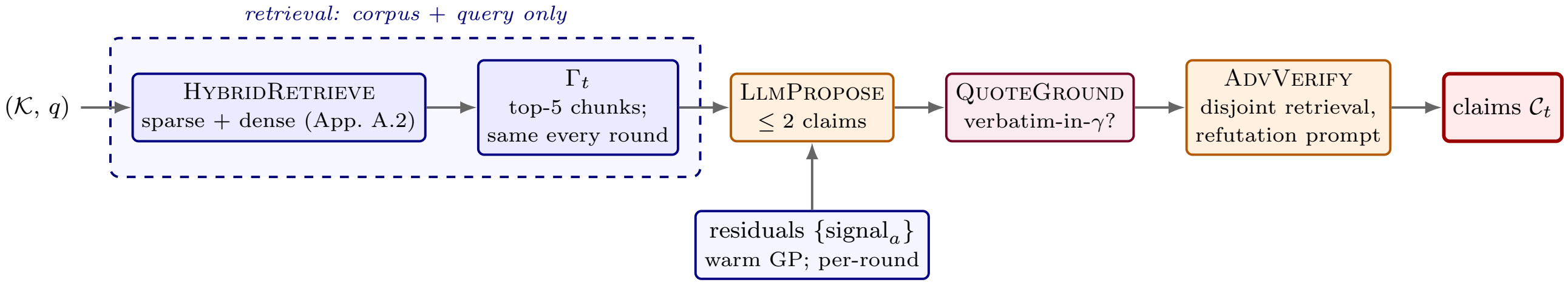
\begin{figure*}[t]
\centering
\resizebox{0.95\textwidth}{!}{%
\begin{tikzpicture}[
  node distance=4.5mm and 6mm,
  font=\footnotesize,
  every node/.style={align=center},
  stage/.style = {rectangle, rounded corners=2pt, draw=blue!50!black,
                  fill=blue!8, thick, minimum height=8mm, inner sep=3pt},
  prop/.style  = {rectangle, rounded corners=2pt, draw=orange!70!black,
                  fill=orange!12, thick, minimum height=8mm, inner sep=3pt},
  filt/.style  = {rectangle, rounded corners=2pt, draw=purple!60!black,
                  fill=purple!8, thick, minimum height=8mm, inner sep=3pt},
  outb/.style  = {rectangle, rounded corners=2pt, draw=red!60!black,
                  fill=red!8, very thick, minimum height=8mm, inner sep=3pt},
  resb/.style  = {rectangle, rounded corners=2pt, draw=blue!50!black,
                  fill=blue!4, thick, minimum height=8mm, inner sep=3pt},
  arr/.style   = {-{Latex[length=2mm]}, thick, draw=black!60},
]
\node[font=\footnotesize] (inp) {$(\mathcal{K},\,q)$};
\node[stage, right=of inp] (retr) {\textsc{HybridRetrieve}\\{\scriptsize sparse + dense (App.~\ref{app:rag-mechanics})}};
\node[stage, right=of retr] (gamma) {$\Gamma_t$\\{\scriptsize top-5 chunks;}\\{\scriptsize same every round}};
\node[prop, right=of gamma] (prop) {\textsc{LlmPropose}\\{\scriptsize $\le 2$ claims}};
\node[filt, right=of prop] (qg) {\textsc{QuoteGround}\\{\scriptsize verbatim-in-$\gamma$?}};
\node[prop, right=of qg] (av) {\textsc{AdvVerify}\\{\scriptsize disjoint retrieval,}\\{\scriptsize refutation prompt}};
\node[outb, right=of av] (cl) {claims $\mathcal{C}_t$};
\draw[arr] (inp) -- (retr);
\draw[arr] (retr) -- (gamma);
\draw[arr] (gamma) -- (prop);
\draw[arr] (prop) -- (qg);
\draw[arr] (qg) -- (av);
\draw[arr] (av) -- (cl);
\node[resb, below=8mm of prop] (res) {residuals $\{\mathrm{signal}_a\}$\\{\scriptsize warm GP; per-round}};
\draw[arr] (res) -- (prop);
\begin{scope}[on background layer]
  \node[draw=blue!45!black, dashed, rounded corners=3pt, thick, fill=blue!3,
        inner sep=2.5mm, fit=(retr)(gamma)] (rbox) {};
\end{scope}
\node[font=\scriptsize\itshape, blue!45!black, above=0.3mm of rbox.north,
      anchor=south] {retrieval: corpus $+$ query only};
\end{tikzpicture}%
}
\caption{The per-round literature pipeline. The diagram encodes two
structural facts: \emph{retrieval} (dashed box) depends only on the corpus
$\mathcal{K}$ and the fixed query $q$, so the top-5 chunks $\Gamma_t$ are
identical every round; and the warm-GP residual signal
$\{\mathrm{signal}_a\}$ enters only at the proposer, steering \emph{which} of
those fixed chunks' facts become claims without changing what is retrieved.
\textsc{QuoteGround} then drops ungrounded claims and \textsc{AdvVerify}
attacks the survivors with a \emph{disjoint} retrieval. Constants and prompts
in Appendix~\ref{app:rag-mechanics}.}
\label{fig:round-flow}
\end{figure*}

The pipeline (Figure~\ref{fig:round-flow}) turns the corpus into the
verified claim set $\mathcal{C}_t$ in three stages, run in sequence, with
each stage guarding against a way the previous one can go wrong.

\emph{Retrieval} narrows the corpus $\mathcal{K}$ to a few on-topic
passages. It fuses a sparse lexical ranker and a dense embedding ranker
over a single fixed query $q$ that names the target property and the
descriptor set $\mathcal{A}$, and returns the top-5 fused chunks $\Gamma$.
Because $q$ is the same in every round, the retrieved chunks $\Gamma$ are
identical every round; the pipeline reads the corpus once, not once per
round. 

The \emph{proposer} reads those chunks and emits at most two claims (the
five-field schema is defined below). Each claim must come with a short
supporting quote, its evidence field $e$, copied from the chunks
$\gamma\subseteq\Gamma$ that the claim cites (the per-claim citation
subset of the round's retrieved chunks). Because the chunks are the same every round, the proposer
is also handed a per-round steer --- a diagnostic signal saying \emph{which}
descriptors to write claims about now (deferred to \S\ref{sec:warm-gp}, as it
is orthogonal to how a claim is checked). Being an LLM, the proposer can go
wrong in two ways, and the next two stages each defend against one: it can
\emph{hallucinate the evidence}, backing a claim with a quote it invented or
paraphrased into existence, or --- even with a genuine quote --- assert a claim
that is \emph{poorly supported}, read out of context or contradicted elsewhere.

The \emph{quote-grounding filter} handles the first: it checks the claim is
anchored to text the corpus actually contains. The proposer must copy, into
$e$, the exact sentence from the retrieved text that backs the claim; the
filter checks that sentence can be found, word for word, inside the cited
chunks $\gamma$. If not, the model reworded or invented it and the claim is
thrown away --- so of two claims asserting the same fact, only the one copying
a real corpus sentence passes, and the variant stating it in the LLM's own
words is dropped (Table~\ref{tab:claim-example} shows this pair). The match
tolerates cosmetic PDF-extraction noise (a dropped hyphen, a broken ligature)
by comparing words present, not punctuation, so artefacts do not cause a
rejection while genuine rewording still does (exact rule in
Appendix~\ref{app:rag-mechanics}). The filter is not a formality: it discards
roughly half of all proposer claims in a typical round, which is what lets the
rest of the paper call the survivors \emph{quote-grounded}.

The \emph{adversarial verifier} handles the second: a claim whose quote is
genuine but which may not be well supported by the literature as a whole. For
each surviving claim it makes a second LLM call whose job is to \emph{argue
against} the claim, using a \emph{disjoint} retrieval --- fresh passages from
the rest of the corpus, excluding the chunks $\gamma$ the claim was built from,
since the same text that supports a claim cannot also test it. If this
challenge turns up nothing, the claim's confidence $\kappa$ is raised (this is
how the accepted claim in Table~\ref{tab:claim-example} reaches $\kappa=0.8$);
if it turns up contradicting evidence, $\kappa$ is lowered; sub-threshold
claims are discarded. Only claims surviving both checks enter $\mathcal{C}_t$.
We explain how $\mathcal{C}_t$ is created and changed during BO rounds below.

\subsubsection{The Claim Tuple}
\label{sec:claim-schema}

At each round $t$ the proposer emits a (possibly empty) set $\mathcal{C}_t$
of five-field tuples
\begin{equation}
    c=(a,\, d,\, \kappa,\, e,\, \gamma),
    \label{eq:claim-schema}
\end{equation}
a descriptor $a\in\mathcal{A}$, a claimed monotonic direction $d$ along
it, a post-verification confidence $\kappa\in[0,1]$, a verbatim corpus
quote $e$, and the citation list $\gamma\subseteq\Gamma$. The LLM proposes all five fields in
this schema, but the tuple that reaches the surrogate is
LLM-\emph{proposed}, not LLM-\emph{certified}: $\kappa$ is overwritten by the
verifier, and $e$, $\gamma$ are checked against the corpus by the
quote-grounding filter. Table~\ref{tab:claim-example} instantiates the schema
on a worked PFAS claim, naming each field's producer and consumer.

\begin{table*}[t]
\centering
\setlength{\tabcolsep}{4pt}
\caption{The five fields of a claim tuple $c=(a,d,\kappa,e,\gamma)$,
instantiated on a worked PFAS claim, with the pipeline component producing each
field and the BO component reading it (\emph{source $\to$ consumer}). The
\emph{accepted} claim copies a real corpus sentence into $e$; the
\emph{rejected} variant states the same fact in the LLM's own words, so the
quote-grounding filter drops it before the verifier. The $\kappa$ shown is the
\emph{post}-verifier value.}
\label{tab:claim-example}
\small
\begin{tabular}{@{}lp{0.24\linewidth}p{0.27\linewidth}p{0.27\linewidth}@{}}
\toprule
Field & Source $\to$ consumer & Accepted claim & Rejected variant \\
\midrule
$a$ (descriptor)
  & proposer $\to$ \LSK, \LGA
  & fluorinated-chain length
  & fluorinated-chain length \\
$d$ (direction)
  & proposer $\to$ \LGA
  & more\_toxic (longer $\Rightarrow$ higher)
  & more\_toxic (longer $\Rightarrow$ higher) \\
$e$ (quote)
  & corpus $\to$ filter
  & \emph{``longer perfluoroalkyl chains increase bioaccumulation and acute toxicity''}
  & \emph{``fluorine content is associated with greater toxicity''} \\
$\gamma$ (citations)
  & retriever $\to$ verifier
  & chunk it was copied from
  & (chunk cited, but quote not found in it) \\
$\kappa$ (confidence)
  & proposer\,+\,verifier $\to$ \LSK, \LGA
  & $0.8$ after the verifier finds no disjoint contradiction
  & --- (never scored: filtered out first) \\
\midrule
Outcome
  &
  & quote is verbatim in $\gamma$ $\Rightarrow$ passes filter, then verifier
  & quote is a paraphrase, absent from $\gamma$ $\Rightarrow$ dropped \\
\bottomrule
\end{tabular}
\end{table*}

The confidence $\kappa$ is the load-bearing scalar: both \LSK{} and \LGA{}
scale their use of a claim by it, so a high-$\kappa$ claim reshapes the GP and
the picker more aggressively. It measures corpus support --- not whether the
claim is true in the abstract, but whether the literature, as filtered through
retrieval and verification, gives us reason to act on it. The loop is in any
case robust to small $\kappa$ errors, since the weight rule of \S\ref{sec:lsk}
absorbs its miscalibrations.

\subsubsection{The warm GP: what makes the claim set evolve}
\label{sec:warm-gp}

The retrieved chunks are the same in every round, so the proposer would keep
emitting the same claims and the claim set $\mathcal{C}_t$ would never change.
The per-round steer promised in \S\ref{sec:literature-pipeline} is what breaks
this: each round we compute a \emph{warm-GP signal}, one number
$\mathrm{signal}_a$ per descriptor $a\in\mathcal{A}$ that measures how badly a
plain fingerprint-only GP predicts the target along that descriptor. We hand
the proposer these numbers so it writes claims about the descriptors that GP
handles worst. Below we define how the signal is computed, then how it enters
the proposer.

\paragraph{How the signal is computed.}
At the start of round $t$ we fit a quick, temporary GP --- the \emph{warm
GP} $\hat f^{\mathrm{warm}}_t$ --- on the labelled data $\mathcal{D}_t$ using
only the plain Tanimoto kernel, with no literature signal in it. For each
labelled molecule $x_i\in\mathcal{D}_t$ we read off its residual,
\begin{equation}
    r_i \;=\; y_i \;-\; \hat\mu^{\mathrm{warm}}_t(x_i),
    \label{eq:warm-residual}
\end{equation}
the gap between the true label and the warm GP's mean prediction. Then, for
each descriptor $a\in\mathcal{A}$, we split $\mathcal{D}_t$ at the median of
that descriptor (by truth value for boolean descriptors) into a high set
$H_a$ and a low set $L_a$, and take the difference of the mean residuals on
the two sides,
\begin{equation}
    \mathrm{signal}_a \;=\;
    \frac{1}{|H_a|}\!\sum_{i\in H_a}\! r_i
    \;-\;
    \frac{1}{|L_a|}\!\sum_{i\in L_a}\! r_i .
    \label{eq:warm-signal}
\end{equation}
A large $|\mathrm{signal}_a|$ means the warm GP is systematically off on one
side of descriptor $a$ --- it under- or over-predicts high-$a$ molecules
relative to low-$a$ ones --- which is exactly the structure a plain
fingerprint kernel cannot see and where literature guidance could help most.
Ranking the descriptors by $|\mathrm{signal}_a|$ gives an ordered list of
\emph{where the fingerprint kernel reads the chemistry worst}, recomputed every
round from the labels in hand.\footnote{A descriptor enters the ranking only once
both sides of its split have at least two labelled molecules, so
$\{\mathrm{signal}_a\}$ is empty at $t=0$ and fills in as labels accumulate.}

\paragraph{How the signal steers the proposer.}
The whole ranking $\{\mathrm{signal}_a\}_{a\in\mathcal{A}}$ is passed to the
proposer as prompt context, alongside the fixed chunks $\Gamma$, with the
worst-ranked descriptor flagged as the one to \emph{prefer if the corpus
supports a claim there}. The steer is deliberately soft: it changes
\emph{which} of the fixed chunks' facts the proposer chooses to write down,
never what those facts are --- the direction and the evidence quote must
still come from $\Gamma$, so the proposer cannot manufacture a claim on a
poorly-predicted axis the corpus is silent about. Descriptors already covered
by a surviving claim are excluded outright (the $\text{axes covered}{<}t$ term
in Algorithm~\ref{alg:method}), pushing the proposer toward fresh axes as the
campaign proceeds.

The warm GP carries no literature signal on purpose: if it already encoded the
claims, its residuals would be small precisely on the axes the literature
likes, and it would steer the proposer back toward what it was already told ---
prejudging its own answer. It is also genuinely throwaway --- once
$\{\mathrm{signal}_a\}$ is read off, it is discarded, and \LSK{}
(\S\ref{sec:lsk}) fits a fresh hybrid-kernel GP on the same labels for the
actual surrogate. The signal enters only the proposer, never retrieval.

Taken together, these three stages plus the warm-GP signal are the
high-level \textsc{LiteraturePipeline} step of Algorithm~\ref{alg:method}.
Its exact rules --- the quote-grounding predicate and its Jaccard threshold
$\theta$, the verifier's confidence multipliers $m^{+}$, $m^{-}$, and the
post-verification threshold $\tau$ --- along with the prompts and the fixed
per-benchmark query, are in Appendix~\ref{app:rag-mechanics}.

\subsection{\LSK: literature-shaped kernel}\label{sec:lsk}

\LSK{} is the first integration point of the literature signal:
the kernel that decides what the GP considers similar. A pure
Tanimoto kernel reads similarity from fingerprint overlap alone --- a
well-validated chemistry default, but a single channel that is silent
about which structural \emph{features} drive the property. \LSK{} keeps
Tanimoto and adds a second, literature-shaped channel: an axis-weighted
RBF over the interpretable descriptor vector $\mathbf{a}(x)$. The hybrid
kernel is the convex combination of the two,
\begin{equation}
    k(x,x') = \alpha\,k_{\mathrm{Tan}}(\phi(x),\phi(x'))
            + (1-\alpha)\,k_{\mathrm{axis}}(\mathbf{a}(x),
              \mathbf{a}(x');\,w_t),
    \label{eq:hybrid-kernel}
\end{equation}
with mixing weight $\alpha\in[0,1]$, length-scale $\ell=1$, descriptor
vectors $\mathbf{a}(x)$ pre-normalised ($z$-scored count entries, boolean
entries in $\{0,1\}$), and a per-axis weighted RBF whose weight vector
$w_t$ is recomputed each round from the surviving claims,
\begin{equation}
    k_{\mathrm{axis}}(\mathbf{a},\mathbf{a}';\,w_t) =
    \exp\!\Big(-\tfrac{1}{2\ell^2}\sum_{j=1}^{d}
    w_{t,j}\,\bigl(a_j-a'_j\bigr)^2\Big).
\end{equation}
The two channels are complementary: Tanimoto reads \emph{global}
substructure overlap (robust but signal-poor per descriptor), while the
axis-weighted RBF reads the \emph{specific} descriptors the literature
considers predictive, weight $w_{t,j}$ setting how much closeness on
descriptor $j$ counts. We fix $\alpha=0.7$ throughout, toward the Tanimoto
end so it stays the backbone while the literature reshapes only the
remaining fraction of the geometry --- enough to bend toward well-supported
descriptors, not enough for one bad claim to dominate. We also keep the descriptor list small ($d=6$
throughout, \S\ref{sec:bench-pfas}) so the weights stay interpretable and the
proposer cannot drift into a space where it cannot ground its claims.

The weights start from a common baseline and are raised for descriptors
with verified literature support, in proportion to the surviving claims'
confidences --- not learned from labels, no hand-tuning, no ARD (exact rule
and rationale in Appendix~\ref{app:lsk-weights}).

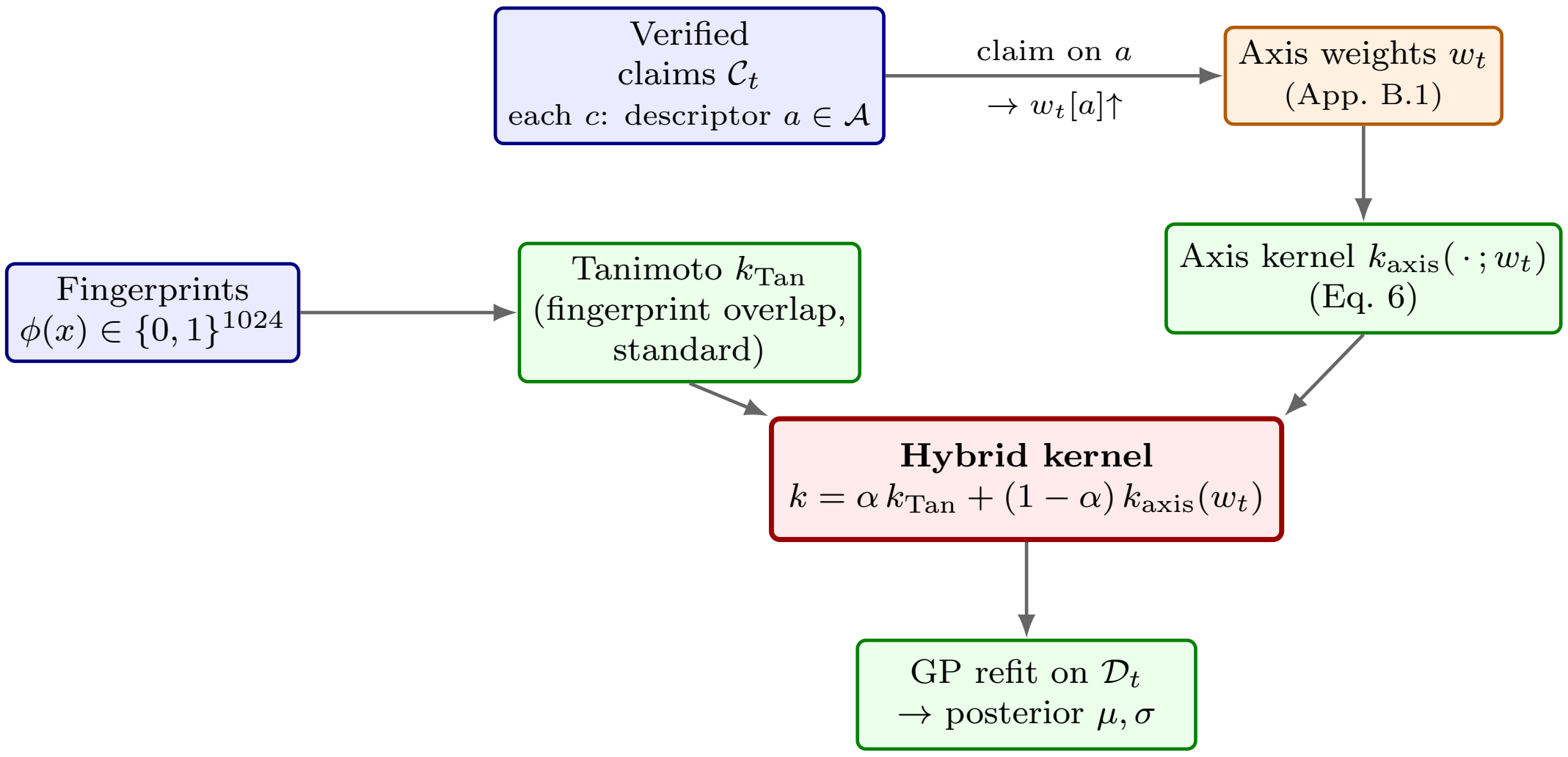
\begin{figure*}[t]
\centering
\resizebox{0.78\textwidth}{!}{%
\begin{tikzpicture}[
  node distance=8mm and 12mm,
  font=\footnotesize,
  every node/.style={align=center},
  data/.style    = {rectangle, rounded corners=2pt, draw=blue!50!black,
                    fill=blue!8, thick, minimum height=8mm, inner sep=3pt,
                    minimum width=22mm},
  axisbox/.style = {rectangle, rounded corners=2pt, draw=orange!70!black,
                    fill=orange!12, thick, minimum height=8mm, inner sep=3pt,
                    minimum width=20mm},
  comp/.style    = {rectangle, rounded corners=2pt, draw=red!60!black,
                    fill=red!8, very thick, minimum height=10mm, inner sep=4pt,
                    minimum width=30mm},
  ker/.style     = {rectangle, rounded corners=2pt, draw=green!50!black,
                    fill=green!8, thick, minimum height=9mm, inner sep=3pt,
                    minimum width=28mm},
  arr/.style     = {-{Latex[length=2mm]}, thick, draw=black!60},
]

\node[data] (claims) {Verified\\claims $\mathcal{C}_t$\\{\scriptsize each $c$: descriptor $a\in\mathcal{A}$}};
\node[axisbox, right=of claims, xshift=16mm] (weights)
  {Axis weights $w_t$\\{\scriptsize(App.~\ref{app:lsk-weights})}};

\draw[arr] (claims) -- (weights)
  node[midway, above, font=\scriptsize] {claim on $a$}
  node[midway, below, font=\scriptsize] {$\to w_t[a]{\uparrow}$};

\node[ker, below=of claims] (tani) {Tanimoto $k_\mathrm{Tan}$\\(fingerprint overlap,\\standard)};
\node[ker, below=of weights] (axis) {Axis kernel $k_\mathrm{axis}(\,\cdot\,;w_t)$\\(Eq.~\ref{eq:hybrid-kernel})};

\draw[arr] (weights) -- (axis);

\node[data, left=of tani, xshift=-6mm] (fp) {Fingerprints\\$\phi(x)\in\{0,1\}^{1024}$};

\draw[arr] (fp) -- (tani);

\node[comp, below=10mm of $(tani)!0.5!(axis)$] (hyb)
  {\textbf{Hybrid kernel}\\$k = \alpha\,k_\mathrm{Tan} + (1-\alpha)\,k_\mathrm{axis}(w_t)$};

\draw[arr] (tani.south) -- (hyb.north west);
\draw[arr] (axis.south) -- (hyb.north east);

\node[ker, below=of hyb] (gp) {GP refit on $\mathcal{D}_t$\\$\to$ posterior $\mu, \sigma$};

\draw[arr] (hyb) -- (gp);

\end{tikzpicture}%
}
\caption{The literature-shaped kernel combines two similarity channels: the
Tanimoto kernel (left), the standard fingerprint-overlap workhorse, and an
axis kernel (right) --- a per-axis-weighted RBF over the descriptor vector
$\mathbf{a}(x)$ whose weights $w_t$ are set online from the verified claims
$\mathcal{C}_t$ (rule in Appendix~\ref{app:lsk-weights}). Because \LSK{} re-fits
the GP every round, a structurally unusual compound that matches the labelled
set on literature-flagged descriptors can still inform its prediction.}
\label{fig:lsk-diagram}
\end{figure*}

Two properties follow. First, $k$ is positive semi-definite
for any $\alpha\in[0,1]$ and non-negative $w_t$ (a convex combination of the
PSD $k_\mathrm{Tan}$ and $k_\mathrm{axis}$), so the GP stays valid with no
fit-time constraints; this is a validity guarantee, not a statement about
optimisation quality. Second, Tanimoto is a graceful fallback: if the
literature goes silent, every $w_{t,j}$ falls to the common baseline floor
$w_\mathrm{base}=0.1$, so the axis term reduces to an \emph{unweighted} RBF over
the descriptor vector --- the same weak descriptor channel for every axis,
rather than vanishing. The kernel is then $k=\alpha\,k_\mathrm{Tan}
+(1-\alpha)\,k_\mathrm{axis}(\cdot;w_\mathrm{base})$, i.e.\ the Tanimoto backbone
plus a small literature-free descriptor contribution; it is \emph{not} exactly a
re-scaled Tanimoto kernel. \LSK{} thus departs from this fixed hybrid only when
the literature has something to say about which descriptors matter --- that is,
in the no-claim limit it does not up-weight any axis above the floor, so no
descriptor is singled out (we do not claim this bounds its worst-case
optimisation outcome). Figure~\ref{fig:lsk-diagram} traces the data flow.

\subsection{\LGA: literature-grounded acquisition with an empirical trust multiplier}\label{sec:lga}

\begin{figure*}[t]
\centering
\resizebox{0.62\textwidth}{!}{%
\begin{tikzpicture}[
  node distance=8mm and 14mm,
  font=\footnotesize,
  every node/.style={align=center},
  data/.style    = {rectangle, rounded corners=2pt, draw=blue!50!black,
                    fill=blue!8, thick, minimum height=8mm, inner sep=3pt,
                    minimum width=22mm},
  llm/.style     = {rectangle, rounded corners=2pt, draw=orange!70!black,
                    fill=orange!12, thick, minimum height=8mm, inner sep=3pt,
                    minimum width=24mm},
  ker/.style     = {rectangle, rounded corners=2pt, draw=green!50!black,
                    fill=green!8, thick, minimum height=8mm, inner sep=3pt,
                    minimum width=26mm},
  comp/.style    = {rectangle, rounded corners=2pt, draw=red!60!black,
                    fill=red!8, very thick, minimum height=12mm, inner sep=4pt,
                    minimum width=70mm},
  pick/.style    = {rectangle, rounded corners=2pt, draw=purple!60!black,
                    fill=purple!8, thick, minimum height=8mm, inner sep=3pt,
                    minimum width=24mm},
  arr/.style     = {-{Latex[length=2mm]}, thick, draw=black!60},
]

\node[ker] (gp) {GP posterior\\$\mu(x), \sigma(x)$\\(from \LSK{} refit)};
\node[data, right=of gp] (cand) {Candidate $x$\\(SMILES + axes)};
\node[llm, right=of cand] (claims) {Claims $\mathcal{C}_t$};

\node[ker, below=of gp] (ucb) {Exploit/explore\\$\mu(x) + \kappa\,\sigma(x)$\\(standard UCB)};
\node[llm, below=of cand] (score)
  {$\rho_C(x) \in [-1,+1]$\\side check + confidence-\\weighted vote};

\draw[arr] (gp) -- (ucb);
\draw[arr] (cand) -- (score);
\draw[arr] (claims) |- (score.east);

\node[comp, below=10mm of $(ucb)!0.5!(score)$] (acq)
  {\textbf{Weighted UCB}\\$\alpha_\mathrm{wUCB}(x) = \mu(x) + \kappa\,\sigma(x) + \lambda_t\,\rho_C(x)$};

\draw[arr] (ucb.south) -- (acq.north west);
\draw[arr] (score.south) -- (acq.north east);

\node[pick, below=of acq] (pick) {Next batch\\$\arg\max_x \alpha_\mathrm{wUCB}(x)$\\(Kriging-Believer)};

\draw[arr] (acq) -- (pick);

\end{tikzpicture}%
}
\caption{Literature-grounded acquisition (\LGA). Each candidate's standard UCB score
$\mu(x) + \kappa\,\sigma(x)$ (left) is augmented by a literature-consistency
score $\rho_C(x)$ (right) computed from the same verified claims
$\mathcal{C}_t$ that \LSK{} uses (Eq.~\ref{eq:rho-c}), scaled by the
empirical trust multiplier $\lambda_t$. Each claim contributes an oriented
\emph{partition} of the candidates along its descriptor, with the preferred
side fixed by the literature; the data-estimated multiplier $\lambda_t\geq 0$
then determines whether and how strongly that literature-derived preference
influences acquisition, attenuating or suppressing it when the labels disagree
but never reversing it.}
\label{fig:lga-diagram}
\end{figure*}
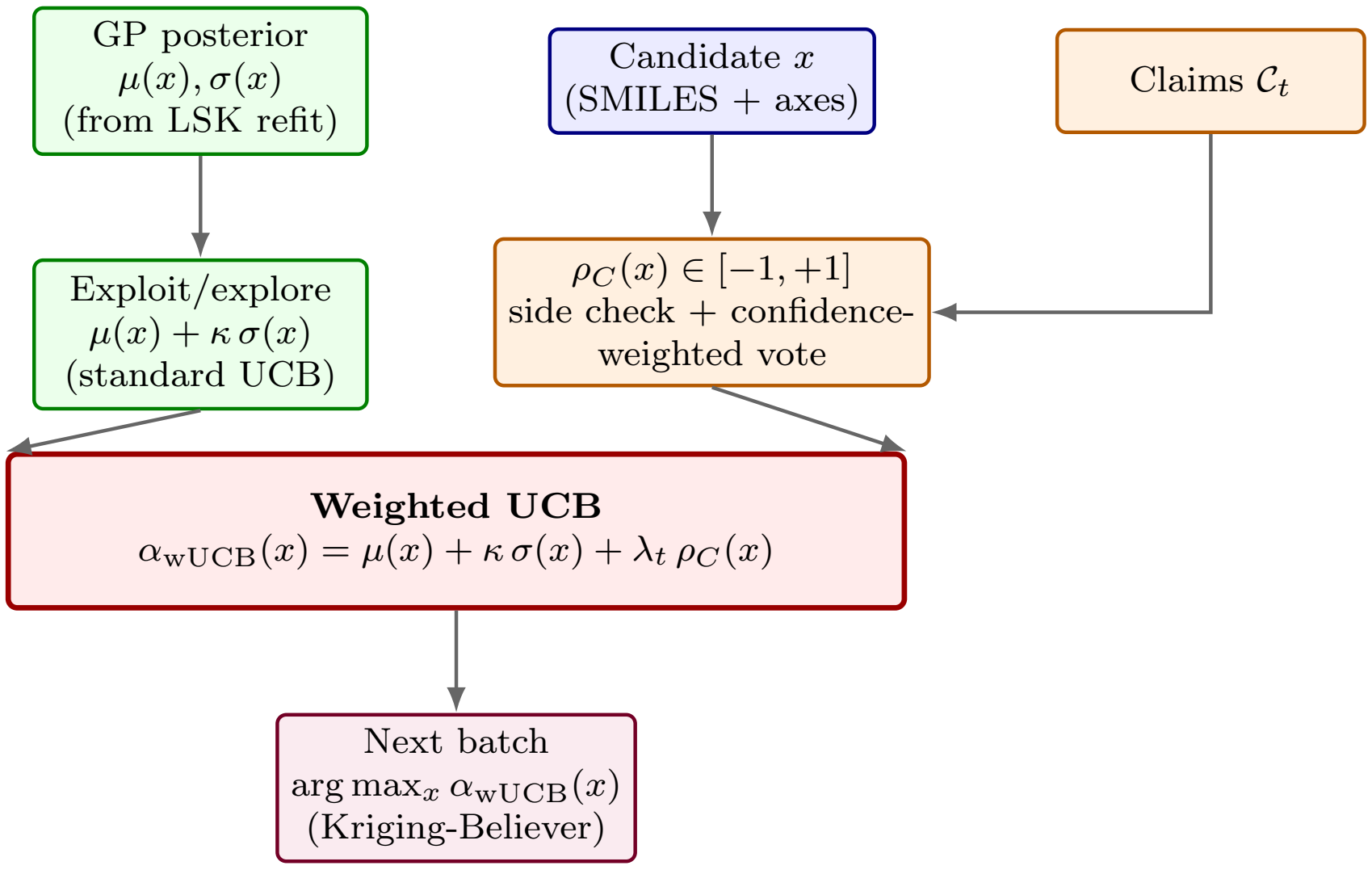

\LGA{} is the second integration point: where \LSK{} reshapes the GP's
view of similarity, \LGA{} reshapes which candidate the loop picks once
the posterior is in hand. Whereas \LSK{} modifies the GP similarity geometry
from descriptor \emph{relevance}, \LGA{} uses the \emph{directional}
information in verified claims to guide candidate selection. The design treats
each claim as an informative but \emph{fallible} prior: the literature names a
relevant descriptor and a preferred direction along it, but a relationship
reported in the literature need not hold for the specific chemical population
or optimisation objective at hand, so applying it unconditionally could inject
a misleading acquisition bias. \LGA{} therefore adds an \emph{empirical trust
multiplier} that controls how much a literature-derived directional claim is allowed
to influence acquisition, according to its agreement with the labels observed
so far. Each claim induces a \emph{partition} of the candidate pool along its
descriptor, with the preferred side fixed by the direction stated in the
literature; the observed data do not set or reverse that direction, they
decide only \emph{whether} and \emph{how strongly} the corresponding bias is
switched on. When the observed relationship is inconsistent with the
literature-derived direction, the gate \emph{suppresses} the bias rather than
inverting it on the basis of a small-sample correlation --- the conservative
choice in the low-label regime this method targets. Concretely, \LGA{}
augments the standard UCB acquisition rule
$\alpha_\mathrm{UCB}(x)=\mu_t(x)+\kappa_\mathrm{UCB}\,\sigma_t(x)$
with an additive literature-consistency term,
\begin{equation}
    \alpha_\mathrm{wUCB}(x) \;=\;
    \underbrace{\mu_t(x) + \kappa_\mathrm{UCB}\,\sigma_t(x)}_{\text{standard UCB}}
    \;+\;
    \underbrace{\lambda_t\,\rho_C(x)}_{\text{claim-consistency bias}},
    \label{eq:wucb}
\end{equation}
where $\rho_C(x)\in[-1,+1]$ measures how strongly the candidate
agrees with the surviving claims and $\lambda_t\in[0,0.5]$ is the
per-round \emph{empirical trust multiplier} defined below --- a scalar,
data-estimated factor that scales the literature bias rather than restricting a
neighbourhood in candidate space, hence ``multiplier'' and not
``trust region''. The
claim-consistency score is a confidence-weighted vote of the
surviving claims,
\begin{equation}
  \rho_C(x) \;=\;
  \frac{1}{\sum_{c\in\mathcal{C}_t}\kappa_c}
  \sum_{c\in\mathcal{C}_t}\kappa_c\,\mathrm{side}_c(x),
  \label{eq:rho-c}
\end{equation}
where $\mathrm{side}_c(x)\in\{-1,0,+1\}$ records which side of the
literature-induced partition of descriptor $a_c$ the candidate $x$ falls on
(the preferred group, the other, or no-information), with the preferred side
fixed by the claim's stated direction $d_c$. Thus $\rho_C$ encodes a
\emph{literature-derived directional preference}, not an independently learned
descriptor--target relationship; its influence on selection is set by the
non-negative multiplier $\lambda_t$ below, which can attenuate or suppress that
preference but, being $\geq 0$, cannot reverse it. For numerical descriptors
the high/low split is by the
median of the \emph{set being scored} --- the candidate pool when $\rho_C$
ranks candidates for acquisition, the labelled set $\mathcal{D}_t$ when
$\rho_C(\mathcal{D}_t)$ feeds the trust multiplier below --- and by the
boolean value directly otherwise.\footnote{The split threshold is thus
relative to the set being scored, never a fixed global cutoff, which is all
that is needed: the gate only compares the \emph{ranks} of $\rho_C$ against
$y$ within $\mathcal{D}_t$, and acquisition only ranks pool candidates against
each other.} When the pipeline returns no claims,
$\rho_C(\cdot)\equiv 0$ and $\alpha_\mathrm{wUCB}$ reduces exactly to
standard UCB; size-$K$ batches come from Kriging-Believer.
Figure~\ref{fig:lga-diagram} shows the two terms combining.

For example, suppose one surviving claim states that higher fluorine count is
associated with greater acute toxicity, with confidence $\kappa=0.8$. This
partitions the candidates into a high-fluorine (preferred) and a low-fluorine
group; with a single claim the confidence cancels in Eq.~\ref{eq:rho-c}, so a
high-fluorine candidate earns $\rho_C=+1$, a low-fluorine one $-1$, and a
candidate at the median $0$. Whether this preference is actually applied is
then decided by the data-estimated multiplier $\lambda_t$ (Eq.~\ref{eq:gate}):
if the labelled set shows high-fluorine compounds tending toward higher
NeglogLD\textsubscript{50}, the Spearman agreement is positive, $\lambda_t$
opens, and acquisition is nudged toward the high-fluorine group at a strength
the data warrant; if the labels show no such agreement, $\lambda_t=0$ and the
claim is withdrawn, leaving plain UCB. The gate scales and switches the
literature's stated preference; it does not re-derive it.

The corpus may name a descriptor that is genuinely real chemistry yet does
not govern the specific target on this pool --- true fluorochemistry that does
not predict acute oral toxicity, say --- and a directional preference applied
at full strength on such a descriptor would mislead acquisition. The
\emph{empirical trust multiplier} $\lambda_t$ is what makes the data decide how much the
literature is trusted: it lets a literature-derived preference inform
acquisition only to the extent that preference is borne out by the labels, and
sets the \emph{magnitude} of that influence. Because $\lambda_t\geq 0$, the gate
can only attenuate or switch off the preference, never flip it. Concretely,
\begin{equation}
    \lambda_t \;=\; \lambda_{\max}\cdot
    \mathrm{clip}\!\Big(
      \rho_\mathrm{Spear}\bigl(\rho_C(\mathcal{D}_t),\,y(\mathcal{D}_t)\bigr),
      \,0,\,1
    \Big),
    \quad \lambda_{\max}=0.5,
    \label{eq:gate}
\end{equation}
so the ceiling $0.5$ in $\lambda_t\in[0,0.5]$ is the base bias strength
$\lambda_{\max}$ scaled by a gate in $[0,1]$, not a separate tuned constant.
The multiplier just asks a simple question of the labels in hand:
\emph{does the literature-induced partition track the objective on the data
seen so far?} Formally, $\rho_\mathrm{Spear}$ is the Spearman rank correlation
between each labelled compound's claim-consistency score $\rho_C$ and its
observed label $y$. When more than one claim survives, this is agreement
between $y$ and the \emph{aggregate} consistency score $\rho_C$, i.e.\ a
data-dependent attenuation of the combined literature guidance rather than an
independent validation of each claim separately. Continuing the example above,
if the high- and low-fluorine groups separate in $\mathcal{D}_t$ in a way that
aligns with the objective, the correlation is positive and $\lambda_t$ opens up
to its ceiling $0.5$, so the preference informs acquisition at full strength;
if fluorine count shows no such agreement in the data, the correlation is near
zero or negative, $\lambda_t$ clips to zero, and $\alpha_\mathrm{wUCB}$ falls
back to plain UCB. Two guards keep this conservative: a non-positive
correlation withdraws the preference entirely rather than inverting it on a
handful of labels, and $\lambda_t$ is held at zero until the labelled set is
large enough for the correlation to mean anything (a fixed minimum of six
observations, so $\lambda_t=0$ at $t=0$). When a literature-named preference
does not help, we do not let it hurt either.

\begin{algorithm}[t]
\caption{\LGBO{}: one BO seed. Retrieval runs \emph{once} before the loop
(the query $q$ is fixed, so the top-5 chunks $\Gamma$ are identical every
round); the per-round \textsc{LiteraturePipeline} step then re-selects from
those fixed chunks --- proposing claims, dropping those whose quote is not
grounded, and adversarially verifying the rest (\S\ref{sec:literature-pipeline})
--- and returns the verified claim set $\mathcal{C}_t$ that \LSK{} and \LGA{}
consume. Exact rules, constants, and prompts are in
Appendix~\ref{app:rag-mechanics}.}
\label{alg:method}
\begin{algorithmic}[1]
\State $\mathcal{D}_0\gets$ random labelled set of size $N_\mathrm{init}$
\State $\Gamma \gets \textsc{HybridRetrieve}(\mathcal{K}, q)$
       \Comment{once per campaign; query $q$ fixed $\Rightarrow$ same chunks every round}
\For{$t=0,\dots,T-1$}
  \State \emph{warm fit:} fit GP $\hat f^\mathrm{warm}_t$ on
         $\mathcal{D}_t$ with pure Tanimoto kernel
  \State $\{\mathrm{signal}_a\}_{a\in\mathcal{A}}\gets$
         per-descriptor residuals from $\hat f^\mathrm{warm}_t$
  \State $\mathcal{C}_t \gets
         \textsc{LiteraturePipeline}(\Gamma,\mathcal{A},\{\mathrm{signal}_a\})$
         \Comment{propose $\to$ quote-ground $\to$ verify (\S\ref{sec:literature-pipeline})}
  \State $w_t\gets$ axis weights from $\mathcal{C}_t$
         (\S\ref{sec:lsk}; App.~\ref{app:lsk-weights})
  \State \emph{hybrid refit:} fit GP $\hat f_t$ on $\mathcal{D}_t$
         with hybrid kernel (Eq.~\ref{eq:hybrid-kernel}, weights $w_t$)
  \State $\rho_C(\cdot)\gets$ claim-consistency map (Eq.~\ref{eq:rho-c});
         $\lambda_t\gets$ empirical trust multiplier (Eq.~\ref{eq:gate})
  \State $B_t\gets$ Kriging-Believer batch under
         $\alpha_\mathrm{wUCB}$ (Eq.~\ref{eq:wucb})
  \State reveal labels;
         $\mathcal{D}_{t+1}\gets\mathcal{D}_t\cup B_t$
\EndFor
\end{algorithmic}
\end{algorithm}

\section{Experimental setup}\label{sec:exp}

The benchmarks --- their pools, targets, and six-descriptor sets ---
are defined with the shared BO setup in \S\ref{sec:problem-bo}. Here we
give the components common to all three: the shared literature corpus
(\S\ref{sec:corpus}), the BO loop and the baselines we compare
(\S\ref{sec:modes}), and reproducibility (\S\ref{sec:repro}).

\subsection{The single shared RAG corpus}\label{sec:corpus}

All three benchmarks are evaluated against one corpus snapshot, built
once and used verbatim for PFAS, polymer, and FreeSolv alike. It is a
general materials science and chemistry corpus that includes more than 100
papers on PFAS, more than 100 papers on polymers, and more than 100 papers
addressing solvation, solvents and solubility. It is thus a \emph{molecular and
materials science} corpus covering all three target domains rather than a
resource curated for any one of them, and no part of it is swapped or
re-curated per benchmark. The snapshot was frozen and indexed before the reported
optimisation runs and is shared, unchanged, across all three benchmarks, all
three LLMs and every seed. Appendix~\ref{app:corpus} summarises its composition.

\subsection{BO loop and modes}\label{sec:modes}

Common configuration: $N_\mathrm{init}=5$, batch size $K=2$, $T=15$
rounds, each of the three local LLMs (Mistral-7B-Instruct,
Llama-3.1-8B, Qwen2.5-3B) served via Ollama with deterministic per-call
seeding (\S\ref{sec:method-determinism}), retrieval top-$k=5$; every
LLM-augmented mode is run under the identical loop once per model. The
model-independent references (\emph{off} and \emph{random}) use no LLM,
and \BoChem{} uses a fixed \texttt{nomic-embed-text} embedder, so
each is run once and shared across the LLM columns. Each
(benchmark, mode, LLM) cell is run across 10 init seeds, and
we report the \emph{top-found property value} at the end of the budget,
\begin{equation}
    y^{*}(t) = \max_{i\in I_t} y(x_i)
\end{equation}
(higher is better; equivalently the pool optimum
$\max_{x\in\mathcal{X}} y(x)$ minus the simple regret), as mean $\pm$ SE
over the 10 seeds.
The primary comparison is the proposed method against the BO
baseline and five reference strategies:

\begin{itemize}
    \item \textbf{BO baseline} (\emph{off}): Tanimoto-only kernel +
    standard UCB acquisition; no LLM in the loop.\footnote{Expected
    improvement (EI) performs similarly to UCB for this plain-BO baseline
    on all three benchmarks: with the Tanimoto kernel on so few labels
    ($n\!\le\!35$) the posterior $\sigma_t$ is nearly flat across the
    unobserved pool, so both rules reduce to ranking by $\mu_t$. We report
    the baseline as UCB for consistency with \LGBO's weighted-UCB
    acquisition.}
    \item \textbf{Random selection}: picks $K$ compounds uniformly at
    random from the full unobserved pool each round (no LLM, no GP at
    the pick stage).
    \item \textbf{Liu et al.}~\citep{liu2024llm} and \textbf{Ciss\'e
    et al.}~\citep{cisse2024large}: two prior LLM-augmented BO
    approaches run under our harness --- an acquisition re-ranker and
    an LLM-only loop respectively (\S\ref{sec:related}).
    \item \textbf{Ramos et al.}~\citep{ramos2023bayesian}: an
    LLM-as-surrogate approach (BO-LIFT style) --- the GP is replaced
    entirely by the LLM, which is shown the serialised observation
    history as in-context examples and predicts a mean and uncertainty
    for each candidate over a random pool subset; a standard UCB then
    selects $K$ from those predictions (\S\ref{sec:related}).
    \item \textbf{\BoChem}~\citep{rankovic2023bochemian}: an
    LLM-as-featuriser GP --- the Tanimoto kernel is replaced by an RBF
    GP over \texttt{nomic-embed-text} embeddings of the SMILES, with the
    same UCB acquisition (\S\ref{sec:related}). All five run on the same
    init seeds, LLM/embedder, and round budget as \LGBO, so that the only
    thing varying is where the LLM enters the loop.
    \item \textbf{\LGBO}: the proposed method --- literature-shaped
    hybrid kernel + gated weighted-UCB acquisition.
\end{itemize}

\paragraph{What the prior-work baselines are, and are not.} The four
prior-work comparisons (Ramos \emph{et al.}, Ciss\'e \emph{et al.}, Liu
\emph{et al.}, \BoChem) are \emph{budget-matched reimplementations under our
harness}, not the configurations published by their authors, and the numbers we
report should be read accordingly. Three differences matter. First, all four are
run on the same 7B-class local models we use throughout (Mistral-7B,
Llama-3.1-8B, Qwen2.5-3B), whereas Ramos \emph{et al.} and Ciss\'e \emph{et
al.} were developed around substantially more capable frontier models; some of
the gap we measure is plausibly model capability rather than method design.
Second, we hold the label budget fixed at the scarce-label setting this paper
targets ($N_\mathrm{init}=5$, $T=15$, $K=2$), which removes the label-spending
warm-start and the long serialised history that \textsc{LLAMBO} and the
LLM-as-optimiser route rely on; we therefore compare against Liu \emph{et al.}
in its budget-neutral re-ranker form (\S\ref{sec:related}) rather than the
full published system. Third, the LLM-only loop is shown a random
$50$-candidate pool subset each round because the full pool does not fit the
context window (the subset size is not the bottleneck,
Appendix~\ref{app:liu-agreement}). These choices are what make the comparison
\emph{budget-matched} --- every method sees the same oracle budget, seeds, and
in-loop model --- but they mean our results characterise how these approaches
behave when ported into the scarce-label regime, and are not a refutation of
their published performance in the settings they were designed for.

Both the baseline and \LGBO{} use a UCB acquisition (\LGBO{} adds the
literature-consistency term to it), so the acquisition family is held
fixed across the comparison and cannot account for the gain;
\S\ref{sec:ablations} isolates the contribution of each \LGBO{} component
directly.
We additionally compare against two no-LLM controls that share the
hybrid kernel and differ from \LSK{} only in how the per-axis weights are
set. The \emph{data-driven} control (\emph{lsk-ard}) sets the weights from
the labels by ARD (automatic relevance determination) rather than from
literature claims, testing whether the labels alone could recover the
descriptor relevance the literature supplies; the \emph{uniform} control
(\emph{lsk-uniform}) fixes every axis to the same literature-free baseline
weight ($w_j{=}w_\mathrm{base}{=}0.1$), so the surrogate keeps a descriptor
channel but no notion of which descriptors matter. These two controls, the
\emph{uniform-kernel $+$ \LGA} and ungated variants, and the no-verifier
variant are the component-isolating configurations, reported in the
ablations (\S\ref{sec:ablations}); all modes share the same loop, schedule,
and seeds.

\subsection{Reproducibility infrastructure}\label{sec:repro}

Each (mode, seed) run writes a bit-reproducible CSV of per-round
metrics and a JSONL trace of every claim extracted, every retrieval
log, and every verification step. Re-running the same configuration
twice yields byte-identical outputs. Code, data snapshots, and a
runbook are deposited at the repository linked under Data
Availability.

\section{Results}\label{sec:results}

\begin{figure*}[t]
    \centering
    \includegraphics[width=0.92\textwidth]{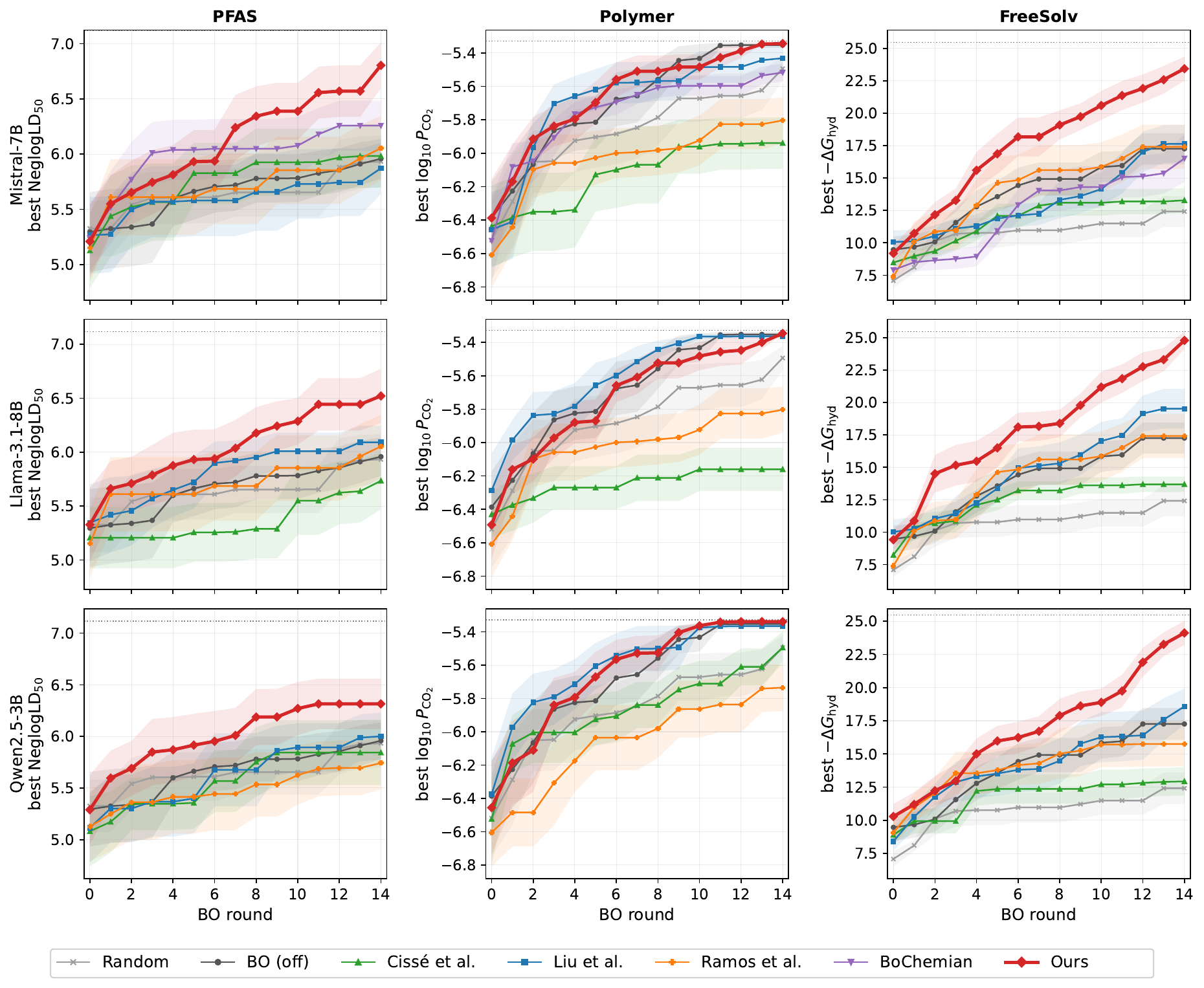}
    \caption{Cumulative best property value over BO rounds ($\pm$1 SE
    bands; higher is better; dotted line is the pool
    best), as a $3\times3$ grid: rows are the three local LLMs
    (Mistral-7B, Llama-3.1-8B, Qwen2.5-3B) and columns are the three
    benchmarks (PFAS, polymer, FreeSolv). The Mistral-7B row shows the full
    strategy set --- full-pool \emph{Random}, \emph{BO (off)}
    (Tanimoto-only GP), the \emph{Ciss\'e et al.} LLM-only loop, the
    \emph{Liu et al.} acquisition re-ranker, the \emph{Ramos et al.}
    LLM-as-surrogate, \emph{\BoChem} (LLM-embedding-feature GP), and
    \emph{Ours} --- the proposed \LGBO{}, labelled \emph{Ours} in the legends
    of this and the following figure; the Llama-3.1-8B and Qwen2.5-3B rows show the LLM-augmented
    methods run for those models plus the model-independent \emph{Random}
    and \emph{BO (off)} references. The same
    runs underlie the numbers in Table~\ref{tab:results}.}
    \label{fig:cumulative-best}
\end{figure*}

We report all three domains on equal footing: the main comparison
against the BO baseline and five reference strategies
(\S\ref{sec:results-main}), then \emph{why} the gain appears
(\S\ref{sec:descriptors}), and finally an extension that lets the LLM
choose the descriptor axes too (\S\ref{sec:closed-loop-descriptors}).
Figure~\ref{fig:cumulative-best} sets the stage with the cumulative best
property value over BO rounds, as a $3\times3$ grid of LLMs $\times$
benchmarks. On PFAS and FreeSolv \LGBO{} (red) climbs toward the pool
best faster than every other strategy under all three LLMs and never
gives the lead back; on polymer every GP-based strategy converges quickly
to a near-flat plateau close to the pool optimum, so there the
discriminating quantity is the tightness of the final property-value
distribution rather than convergence speed --- where \LGBO{} still
finishes ahead.

\subsection{Main comparison on PFAS, polymer, and FreeSolv}\label{sec:results-main}

Table~\ref{tab:results} reports the top-found property value (mean
$\pm$ SE, higher is better) for \LGBO{} against the BO baseline and the
five reference strategies, on each benchmark under the identical
35-label budget, with the LLM-augmented methods shown for all three local
LLMs (Mistral-7B, Llama-3.1-8B, Qwen2.5-3B) and, for each, an italic
\emph{Mean (3 LLMs)} row. Because the model-independent references cannot be
run per-LLM, we take this three-LLM mean as the primary comparison: it
summarises each method's performance across the evaluated local LLMs rather
than spotlighting a single model--benchmark pairing. (The three models are a
small, purposively chosen sample and the ten init seeds are shared across them,
so the mean is a descriptive summary, not a claim that model choice is
eliminated; inferential comparisons use the paired seed-level statistics of
\S\ref{sec:results-main}.) On the mean rows \LGBO{} is the best mode on all three benchmarks, and it is
also best under every individual LLM; the paired analysis below shows this
numerical lead is statistically supported on PFAS and FreeSolv but not on the
saturated polymer pool, where it amounts to a tie with plain BO.
On PFAS it lifts the top-found $\nlld$ to $6.804$ (Mistral-7B), $6.522$
(Llama-3.1-8B), and $6.315$ (Qwen2.5-3B), well above the BO baseline's $5.958$ and
full-pool random's $5.933$ toward the pool best of $7.118$. On FreeSolv
it reaches $-\Delta G_\mathrm{hyd}$ of $23.440$ (Mistral-7B), $24.795$
(Llama-3.1-8B), and $24.120$ (Qwen2.5-3B)~kcal/mol --- the Llama-3.1-8B run all but reaches
the pool best of $25.470$ --- against $17.258$ for plain BO and $12.414$
for random. On polymer, where plain BO already saturates near the pool
optimum of $-5.328$ ($-5.352$ for the BO baseline), the competing
approaches are far more competitive than on the other two benchmarks ---
several GP-based modes land within a few thousandths of the optimum ---
yet \LGBO{} still finishes on top ($-5.344$/$-5.347$/$-5.339$ across the
three LLMs, all above the BO baseline) and, together with its
kernel-only variant, achieves the tightest final distribution of any
mode (SE $\approx 0.004$, several times tighter than random's $0.072$).
That the competitors close in precisely where the fingerprint GP is
already strong is itself the point, which we unpack
in \S\ref{sec:descriptors}. The advantage is an effect of the method,
not of a lucky model: Llama-3.1-8B is strongest in absolute terms (its
FreeSolv \LGBO{} run of $24.795$ is the single best LLM result), but the
qualitative picture is identical across all three, so we treat them with
equal weight.

\paragraph{Why the reference strategies fall short here, and where.} Under
this scarce-label harness no reference strategy improves over plain BO on all
three domains; each falls short somewhere (Table~\ref{tab:results}), and the
pattern splits cleanly by what a method does to the surrogate. We read these as
statements about the budget-matched reimplementations of \S\ref{sec:modes} in
the low-label regime, not about the methods as published. The gap between the random floor and
the BO ceiling is set by how much signal the fingerprint GP can extract:
on PFAS the descriptors and fingerprints are near-uninformative
($R^2=0.025$, \S\ref{sec:descriptors}), so plain BO barely separates from
random ($5.958$ vs.\ $5.933$) and there is large headroom for an LLM's
parametric chemistry knowledge to fill (FreeSolv is a similar
descriptor-poor case); on polymer the GP works well and lifts the
top-found value far above random ($-5.352$ vs.\ $-5.494$). Methods that
\emph{replace or re-featurise} the surrogate capture the PFAS/FreeSolv
headroom but throw away the polymer signal: Ramos on Mistral-7B ($6.454$)
and \BoChem{} ($6.258$) beat BO on PFAS yet both drop below it --- Ramos
below random --- on polymer ($-5.74$/$-5.80$/$-5.74$ and
$-5.94$/$-6.16$/$-5.49$ respectively), and Ciss\'e's LLM-only loop
reverts to random search on PFAS and collapses below the random floor on
polymer. Methods that \emph{keep} the GP cannot exceed it: the Liu et
al.~\citep{liu2024llm} re-ranker is handed the GP's UCB top-$20$ shortlist
with no corpus in the prompt, so it returns UCB's own first-ranked
candidate in $87$--$96\%$ of rounds (Appendix~\ref{app:liu-agreement})
and stays within noise of BO. Every prior method, in this budget-matched form, either leaves the LLM no
lever on the surrogate or hands it a regression/re-featurisation job it cannot
do from a few dozen labels with a 7B-class model.

\LGBO{} sidesteps this trade-off by never asking the LLM to regress,
propose, or featurise. It asks only for qualitative, quote-grounded
directional claims --- ``more fluorine raises toxicity'' --- injected into
the GP's kernel geometry and acquisition rule, leaving the calibrated
fingerprint surrogate intact; the literature signal is \emph{added to} the
GP rather than substituted for it, and the empirical trust multiplier withdraws it
whenever it disagrees with the labels so far (\S\ref{sec:ablations}), so
even a wrong claim cannot do the damage an unguarded LLM regressor or
LLM-only pick does. \LGBO{} is therefore the only LLM-augmented method in our comparison that
never degrades the optimiser on any of the three domains --- it leads on the
two descriptor-poor pools and holds parity on the saturated one --- so the
advantage is a property of \emph{where} the LLM enters the loop, not of any
single model.

\input{v7_tables/main_combined.tex}

\paragraph{Paired seed-level significance.} Because the ten init seeds are
shared across methods, we test the headline comparisons directly with a paired
analysis rather than relying on the overlap of standard errors. For each
benchmark and LLM we take $\Delta_s=y^{*}_{\LGBO,s}-y^{*}_{\mathrm{base},s}$
over the common seeds, and report the mean paired $\Delta$, a 95\% percentile
bootstrap CI, and the win/tie/loss count (Table~\ref{tab:paired-bootstrap},
Appendix~\ref{app:paired}). The picture is consistent with the means and more
honest about where the gain is firm: against plain BO, \LGBO{} is paired-significant on
FreeSolv under all three LLMs (mean $\Delta\approx 6$--$8$, CIs well above zero)
and on PFAS under Mistral-7B ($+0.846$) and Llama-3.1-8B ($+0.563$), while on
PFAS under Qwen2.5-3B the gain is positive but not significant
($+0.357$, CI $[-0.167,+0.923]$). On polymer, where plain BO already sits at
the pool optimum, no method separates from it (CIs straddle zero) --- the
expected null in the saturated regime. So \LGBO's advantage over plain BO is
statistically supported on the two descriptor-poor benchmarks and a wash,
rather than a loss, on the saturated one.

\subsection{Are the descriptors doing the work, or the literature?}
\label{sec:descriptors}
Before attributing the gain to the literature, we probe a mundane
alternative: that the six structural descriptors fed to the kernel are
simply good \emph{linear} predictors of toxicity, so that \emph{any} method
exploiting them --- with or without an LLM --- would win. An ordinary
least-squares fit of $\nlld$ on the six PFAS descriptors over the full $N=499$
pool explains almost nothing ($R^2=0.025$); the polymer descriptors are only
somewhat more linearly predictive ($R^2=0.186$ over $N=695$), and FreeSolv sits
empirically at the descriptor-poor PFAS end. We read this narrowly: a
\emph{linear} map from these descriptors to the target is inadequate (a
nonlinear regressor might extract more), so the descriptors are not a
ready-made linear surrogate --- which is enough to motivate using them as a
prior rather than a value model.

Yet a representation that is a \emph{poor linear predictor} can still
\emph{succeed as a prior}, because the descriptor set is not a hidden
regression model but a human-readable \emph{vocabulary} in which the
literature states directional claims (``more fluorine raises toxicity'').
\LGBO{} never asks the literature to predict $\nlld$, only for each axis's
direction and importance, which \LSK{} and \LGA{} spend as kernel geometry
and acquisition re-ranking rather than as a value estimate
(\S\ref{sec:lsk}--\ref{sec:lga}). The low $R^2$ then does two jobs. It
rules out a leaky representation: the no-LLM control that learns the same
per-axis weights from labels alone (\emph{lsk-ard}, \S\ref{sec:ablations})
reaches only $6.019$ on PFAS --- essentially the BO baseline's $5.958$ and
far short of \LGBO{}'s three-LLM mean of $6.547$ --- so re-weighting toward the
descriptors without the literature's directional claims buys almost nothing. And it
pins down the regime the method is built for: allocating queries helps
most exactly where predicting values is weakest, which is why the more
predictive polymer descriptors leave little headroom for any re-weighting
scheme to separate from plain BO.

\subsection{Closing the last open loop: letting the LLM choose the axes}
\label{sec:closed-loop-descriptors}
The descriptor set $\mathcal{A}$ is the one part of \LGBO{} still authored
by a domain expert and held fixed: the per-round literature reading, the
kernel geometry, and the acquisition re-ranking are all produced inside
the loop by the same small local LLM. A natural question is whether the
axis list itself can be handed to that in-loop model too, making
descriptor selection part of the closed loop rather than an external
input.

We test this directly on PFAS. We expose a fixed registry of $20$
RDKit-computable structural descriptors --- the six canonical PFAS axes of
Table~\ref{tab:descriptors} plus fourteen further chemically motivated features (chain-length
counters such as \texttt{longest\_fluorinated\_chain} and
\texttt{cf2\_count}, ratio features such as \texttt{fluorine\_carbon\_ratio},
head-group and linkage flags, and coarse composition counts; the full
registry is listed in Appendix~\ref{app:registry}, Table~\ref{tab:registry}) --- and ask
the in-loop LLM to \emph{select} the six it will optimise with, before any
BO round begins. Everything downstream is unchanged: the selected six
become $\mathcal{A}$, and the same model then runs the full \LGBO{} loop
over them (\emph{self-select}: one model both chooses the axes and drives
the optimisation), under the identical protocol --- 10 deterministic
seeds, $N_{\mathrm{init}}=5$, $T=15$ rounds. We compare the
resulting top-found $\nlld$ against the full PFAS column of
Table~\ref{tab:results}.

\begin{table*}[t]
\centering
\caption{Closed-loop descriptor selection on PFAS, against the full
baseline field (mean $\pm$ SE of top-found $\nlld$ at round 14;
higher is better; pool best $7.118$). The three left columns are the in-loop
LLMs; the \textbf{Mean} column averages a method over the three LLMs and is the
basis for comparison, as a summary across the evaluated local LLMs that makes
the LLM-dependent methods comparable to the model-independent references
(a descriptive summary, not a claim that model choice is eliminated).
\emph{Self-select} lets each LLM pick its six
descriptors from a fixed 20-descriptor registry, then run the full
\LGBO{} loop; \emph{hand-authored} is the expert-fixed six from
Table~\ref{tab:results}. \emph{Random}, \emph{BO}, and \BoChem{} use no
in-loop chat LLM and are shared across columns. In the \textbf{Mean} column the
best value is in \textbf{bold} and the second-best \underline{underlined};
averaged over the three LLMs both \LGBO{} variants clear every no-LLM
reference, hand-authored leads and self-select follows.}
\label{tab:closed-loop-descriptors}
\small
\setlength{\tabcolsep}{5pt}
\begin{tabular}{@{}l ccc c@{}}
\toprule
Method & \multicolumn{3}{c}{In-loop LLM} & Mean \\
\cmidrule(lr){2-4}
 & Mistral-7B & Llama-3.1-8B & Qwen2.5-3B & (3 LLMs) \\
\midrule
\multicolumn{5}{@{}l}{\emph{Shared references (no in-loop LLM)}} \\
Random                   & \multicolumn{3}{c}{---} & $5.933$ \\
BO baseline (off)        & \multicolumn{3}{c}{---} & $5.958$ \\
\BoChem~\citep{rankovic2023bochemian} & \multicolumn{3}{c}{---} & $6.258$ \\
\midrule
\multicolumn{5}{@{}l}{\emph{Prior-work LLM baselines}} \\
Ramos et al.~\citep{ramos2023bayesian}   & 6.454 & 6.053 & 5.742 & 6.083 \\
Ciss\'e et al.~\citep{cisse2024large}    & 5.982 & 5.734 & 5.843 & 5.853 \\
Liu et al.~\citep{liu2024llm}            & 5.872 & 6.091 & 6.001 & 5.988 \\
\midrule
\multicolumn{5}{@{}l}{\emph{\LGBO{} (ours)}} \\
Self-select (LLM-chosen axes)   & 6.426 & 6.147 & 6.700 & \underline{6.424} \\
Hand-authored axes              & 6.804 & 6.522 & 6.315 & \textbf{6.547} \\
\bottomrule
\end{tabular}
\end{table*}

The selection is coherent and stable rather than arbitrary. Across all
three models the six canonical, mechanistically central axes --- fluorine
count and \texttt{is\_perfluorinated} above all --- are recovered on every
seed, and each model then adds a small, model-specific set of extensions:
Mistral-7B consistently reaches for \texttt{longest\_fluorinated\_chain} and
an ether-oxygen count, Llama-3.1-8B for the fluorine-to-carbon ratio and a
\texttt{cf2} counter, and Qwen2.5-3B for the sulfonate and branching flags
alongside \texttt{cf2\_count}. The in-loop model, in other words,
independently rediscovers most of the expert vocabulary and diverges only
at the margins.

The optimisation outcome (Table~\ref{tab:closed-loop-descriptors}) is the
main point, and it holds against the full baseline field, not just plain
BO. Placed among all eighteen configurations, \LGBO{} variants take
\emph{both} top slots in every LLM column, and self-select places in the
top tier throughout: it is the best mode under Qwen2.5-3B ($6.700$, the
second-best result in the entire study behind only hand-authored
\LGBO{}-Mistral-7B) and the second-best under Llama-3.1-8B, and under Mistral-7B
it clears every prior-work baseline except Ramos, which it essentially matches
($6.426$ vs.\ $6.454$). Every self-select run comfortably
clears the BO baseline, random selection, and \BoChem, so closing this
last loop does not break the method --- and for Qwen2.5-3B it is a net gain over
the expert-fixed axes ($6.700$ vs.\ $6.315$). The descriptor-selection
step can therefore be closed-loop without sacrificing the method's edge.
Because the same axis list is consumed either way, the interface accepts
an expert-authored set
and an LLM-selected set interchangeably; we report the hand-authored route
in the main results because it is the reproducible expert stand-in, but
these runs show the axes themselves need not stay outside the loop.

\section{Ablation study: contributions and interactions of literature-informed components}\label{sec:ablations}

Beyond evaluating the overall performance of \LGBO{}, we investigate the
mechanisms underlying its empirical gains. Specifically, we distinguish the
effects of descriptor augmentation, literature-informed descriptor weighting,
literature-guided acquisition, and the interaction between surrogate-level and
acquisition-level knowledge integration, using matched experimental
configurations. We do this on PFAS --- the domain where the surrogate is most
starved of signal and the literature therefore has the most to add.

The matched configurations differ in one component at a time. The two no-LLM
kernel controls use the identical hybrid kernel and differ from \LSK{} only in
how the per-axis weights are set. The \emph{uniform} control (\emph{lsk-uniform},
\S\ref{sec:modes}) fixes every axis to the same literature-free baseline weight
($w_j{=}w_\mathrm{base}{=}0.1$ for all $j$), so the surrogate has a descriptor
channel but no notion of \emph{which} descriptors matter. The \emph{data-driven}
control (\emph{lsk-ard}, \S\ref{sec:modes}) learns the weights by ARD from the
labels instead of from literature claims, testing whether the labelled data alone
could recover the relevance the literature supplies. On the acquisition side,
\emph{uniform-kernel $+$ \LGA{}} keeps the full gated literature acquisition but
pins the kernel to the uniform floor weights, and the ungated variant holds the
acquisition multiplier at full strength $\lambda_t=0.5$ every round.
Table~\ref{tab:ablation-rq} states the questions these configurations answer and
maps each to its comparison; Table~\ref{tab:ablation} reports the underlying
values.

\begin{table*}[t]
\centering
\small
\caption{Research questions of the ablation study and the matched comparison that
answers each one (PFAS). $\Delta$ is the difference in final top-found NeglogLD50
on the three-LLM mean, computed from the values in Table~\ref{tab:ablation} and
the text; it is descriptive, not a significance test. Paired seed-level
confidence intervals for the interaction are in Table~\ref{tab:interaction}.}
\label{tab:ablation-rq}
\begin{tabular}{@{}p{0.29\textwidth}p{0.27\textwidth}r p{0.27\textwidth}@{}}
\toprule
Research question & Comparison & $\Delta$ & Interpretation \\
\midrule
Does descriptor augmentation alone explain the improvement?
  & uniform kernel ($6.187$) vs.\ BO baseline ($5.958$)
  & $+0.229$
  & Effect of adding a descriptor channel and the associated kernel change \\
Does literature-informed weighting add value?
  & \LSK{} ($6.269$) vs.\ uniform kernel ($6.187$)
  & $+0.082$
  & Incremental effect of literature-specific weighting under matched conditions; small on its own \\
How does literature-informed weighting compare with learned weighting?
  & \LSK{} ($6.269$) vs.\ \emph{lsk-ard} ($6.019$)
  & $+0.250$
  & Relative performance under the 35-label budget \\
Does \LGA{} add value to \LSK{}?
  & full \LGBO{} ($6.547$) vs.\ \LSK{} ($6.269$)
  & $+0.278$
  & Incremental contribution of acquisition guidance \\
Does \LGA{} help with a uniform kernel?
  & uniform $+$ \LGA{} ($6.176$) vs.\ uniform kernel ($6.187$)
  & $-0.011$
  & Acquisition effect without literature-specific kernel weighting \\
Do the components interact?
  & difference-in-differences of the two rows above
  & $+0.289$
  & Evidence of complementarity; paired CI excludes zero for Mistral-7B only \\
\addlinespace[2pt]
Does the trust multiplier help?
  & gated ($6.547$) vs.\ ungated ($6.433$) \LGBO{}
  & $+0.114$
  & Effect of withdrawing unsupported acquisition guidance \\
Does the adversarial verifier help optimisation?
  & full ($6.547$) vs.\ no-verifier ($6.495$) \LGBO{}
  & $+0.052$
  & Near-neutral; the verifier's role is provenance \\
\bottomrule
\end{tabular}
\end{table*}

\begin{figure*}[t]
    \centering
    \includegraphics[width=\textwidth]{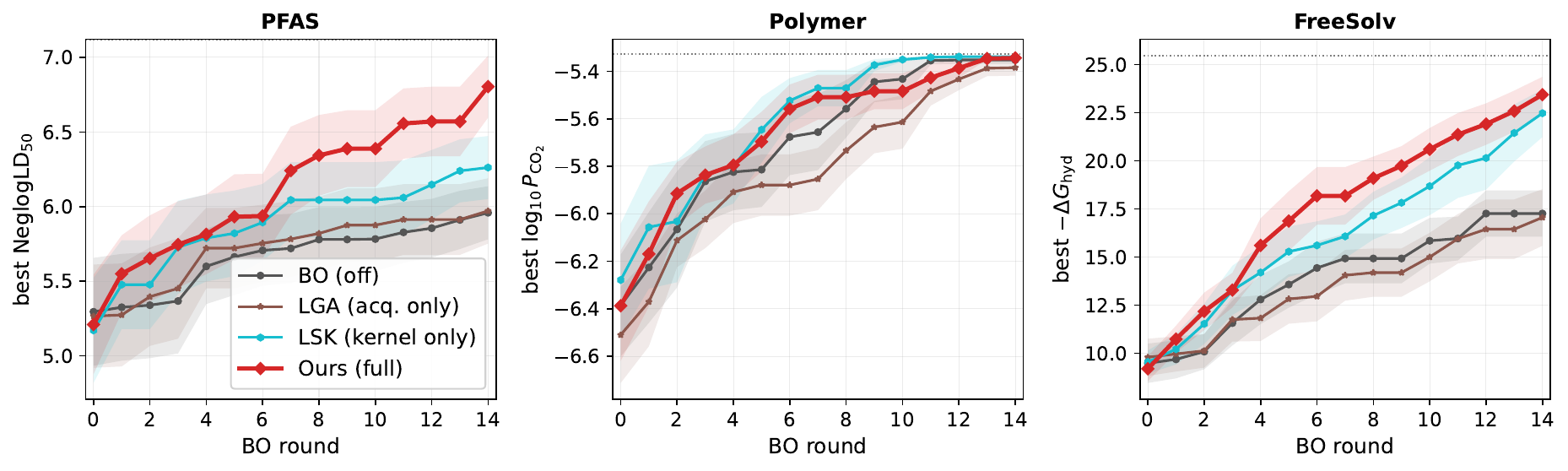}
    \caption{Component decomposition on the Mistral-7B track (cumulative
    best property value over BO rounds; $\pm$1 SE
    bands; higher is better; dotted line is the pool best), one panel per
    benchmark. \emph{BO (off)} is the plain Tanimoto GP; \LSK{} adds the
    literature-shaped kernel only; \LGA{} adds the literature-grounded
    acquisition only; and \emph{Ours (full)} --- the proposed \LGBO{}, so
    labelled in the legend --- combines both. On PFAS and FreeSolv the
    kernel component (\LSK) carries most of the standalone gain while the
    acquisition component (\LGA) alone stays close to plain BO; the two
    nonetheless compose, so the full \LGBO{} clears both single-component
    variants. On polymer, where plain BO is already near the pool optimum,
    \LSK{} again carries the gain and the full method matches it with the
    tightest final distribution.}
    \label{fig:components}
\end{figure*}

Coverage is as follows, and we state it explicitly because the
configurations differ in how widely they were run. Every LLM-dependent
variant in Table~\ref{tab:ablation} --- the acquisition-only \LGA{},
\emph{uniform-kernel $+$ \LGA}, the ungated variant, the no-verifier
variant, and the full \LGBO{} --- is run for all three in-loop LLMs on the
same ten seeds, and is reported per LLM with a \emph{Mean (3 LLMs)} column.
The no-LLM controls (\emph{lsk-ard}, \emph{lsk-uniform}, \BoChem{}) have no
model to vary, so each is a single run shared across the LLM columns; we
therefore compare against them on the mean, which summarises performance
across the evaluated local LLMs and places the literature-driven method on a
comparable footing with the model-independent controls. The one
configuration not run across all three LLMs is the kernel-only \LSK{}
variant of Figure~\ref{fig:components}, which is reported on the shared
Mistral-7B track only; its three-LLM mean of $6.269$, quoted below, is
therefore the average of per-LLM \LSK{} runs reported in the component
decomposition rather than a row of Table~\ref{tab:ablation}.
Averaged over the three LLMs, the full \LGBO{} ($6.547$) clears every
no-LLM control --- \emph{lsk-uniform} ($6.187$), \emph{lsk-ard} ($6.019$) and
the BO baseline ($5.958$) --- as well as the ungated variant ($6.433$). This gate ablation also settles the
acquisition-family question: the BO baseline, gated \LGBO{}, and ungated
\LGBO{} all use a UCB acquisition, yet gated and ungated \LGBO{} differ
sharply, so the gain is the literature bias, not the acquisition rule.
Figure~\ref{fig:components} decomposes the two
components over BO rounds: the literature-shaped kernel (\LSK{}, kernel
only), the literature-grounded acquisition (\LGA{}, acquisition only),
and the full \LGBO{} that combines them, against plain BO.

{\renewenvironment{table}[1][]{\begin{table*}}{\end{table*}}%
\input{v7_tables/ablation.tex}}

\begin{figure*}[t]
    \centering
    \includegraphics[width=\textwidth]{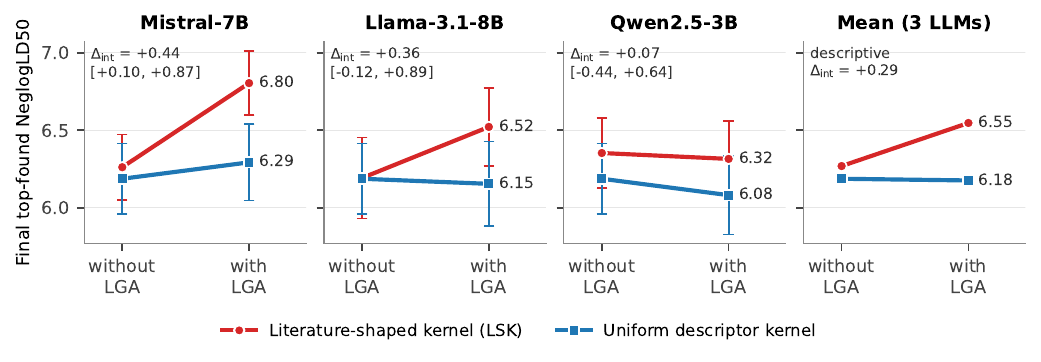}
    \caption{\LSK{}$\times$\LGA{} interaction on PFAS. Each panel shows the final
    top-found NeglogLD50 (mean $\pm$1 SE over the ten shared seeds) for the
    literature-shaped kernel (\LSK{}) and the uniform descriptor kernel, without
    and with literature-grounded acquisition (\LGA{}). The uniform kernel without
    \LGA{} uses no LLM and is shared across panels. Annotations give the paired
    difference-in-differences $\Delta_{\mathrm{int}}$ with its 95\% bootstrap CI
    (Table~\ref{tab:interaction}). The right panel averages the three per-LLM cell
    means; its $\Delta_{\mathrm{int}}$ is descriptive and carries no interval.
    Non-parallel lines indicate interaction: \LGA{} lifts \LSK{} under Mistral-7B
    and Llama-3.1-8B but not on the uniform kernel. Under Qwen2.5-3B, \LGA{} does
    not raise \LSK{}, and its positive $\Delta_{\mathrm{int}}$ comes from \LGA{}
    lowering the uniform kernel more.}
    \label{fig:interaction}
\end{figure*}

Two conclusions follow, and both track exactly what
\S\ref{sec:descriptors} predicts for a descriptor-poor domain. \emph{It
is the literature, not the data, that supplies the descriptor relevance
--- most clearly where the data are least informative.} The data-driven
control (\emph{lsk-ard}, which learns per-axis weights from labels alone)
stays at the BO baseline on PFAS, well short of \LGBO{}
(\S\ref{sec:descriptors}): with the descriptors near-uninformative there is
too little signal in $\le35$ labels to learn which ones matter, so it is
the verified literature claims that supply the direction. This is the
scarce-signal regime the method is built for, and the mirror image of the
near-saturated polymer case where re-weighting has no headroom to exploit.
The uniform control sharpens the same point from the other side. Equal,
literature-free weights (\emph{lsk-uniform}) reach $6.187$ on PFAS --- above both
the BO baseline ($5.958$) and \emph{lsk-ard} ($6.019$), confirming that part of
the benefit is simply having a descriptor channel at all --- yet they fall short
of the literature-weighted kernel and the full method on the three-LLM mean
(\LSK{} $6.269$, \LGBO{} $6.547$). Both of these no-LLM controls are
model-independent, so they are compared on the same mean footing as the
LLM-dependent methods. The separation also holds at the seed level on the
shared Mistral-7B track: paired over the ten seeds, \LGBO{} beats
\emph{lsk-uniform} on five and ties on the other five, never losing ($+0.617$
mean paired gain). So the gain is not merely an artefact of the hybrid-kernel
architecture --- a uniform descriptor kernel reaches only $6.187$. To separate
the literature's \emph{kernel-weighting} contribution from its
\emph{acquisition} one, we run the matched control the earlier version of this
work left open: \emph{uniform-kernel $+$ \LGA}, which keeps the full gated
literature acquisition but pins the kernel to the uniform floor weights. It
reaches $6.176$ on the three-LLM mean ($6.293$/$6.154$/$6.081$ for
Mistral-7B/Llama-3.1-8B/Qwen2.5-3B) --- essentially level with the uniform kernel
alone ($6.187$) and well below the full method ($6.547$). In other words,
adding literature acquisition to a \emph{generic} descriptor kernel adds almost
nothing on average, whereas adding it to the \emph{literature-shaped} kernel
lifts \LSK{} from $6.269$ to $6.547$. This is a \emph{positive interaction}
between the two components rather than two independent additive gains: \LGA{}
contributes little on its own kernel but materially once \LSK{} has concentrated
the posterior on the literature-flagged descriptors. We quantify it with the
paired difference-in-differences on the shared seeds, $\Delta_{\mathrm{int},s}
=(y^{*}_{\LSK+\LGA,s}-y^{*}_{\LSK,s})-(y^{*}_{\mathrm{Unif}+\LGA,s}
-y^{*}_{\mathrm{Unif},s})$: $\Delta_{\mathrm{int}}=+0.437$ (95\% bootstrap CI
$[+0.101,+0.874]$) on Mistral-7B, $+0.362$ ($[-0.118,+0.890]$) on Llama-3.1-8B,
and $+0.068$ ($[-0.440,+0.639]$) on Qwen2.5-3B --- positive throughout and
significant on the strongest base model (Table~\ref{tab:interaction}). The
reading in these settings is therefore that literature-specific kernel
weighting is what lets the acquisition guidance pay off here, and the combined
method benefits from the posterior geometry the
literature-weighted descriptors induce; we do not claim either component alone
accounts for the full gain. Figure~\ref{fig:interaction} shows the factorial
directly. On the three-LLM mean, adding \LGA{} to \LSK{} raises the final
objective by $+0.278$ while adding it to the uniform kernel changes it by
$-0.011$, a descriptive difference-in-differences of $+0.289$. This aggregate
contrast is not a significance test: the paired interaction intervals above
exclude zero for Mistral-7B only and are inconclusive for Llama-3.1-8B and
Qwen2.5-3B. We also note what these ablations do and do not isolate. They
separate the mechanisms by which retrieved knowledge is \emph{integrated} into
the loop; they do not measure the incremental value of external retrieval over
the knowledge an LLM already holds from pre-training, which would require a
matched no-retrieval control.

\emph{Why the interaction looks the way it does.} The acquisition-only
variant (\LGA) sits at $5.894$ on the three-LLM mean --- essentially the BO
baseline ($5.958$) and below every hybrid-kernel variant --- so literature
acquisition on the \emph{plain Tanimoto} kernel is also roughly neutral, just
as it is on the uniform hybrid kernel. The mechanism is the one anticipated in
\S\ref{sec:descriptors}: on its own, the literature-consistency term only
re-orders candidates of comparable posterior value, and on the near-blind PFAS
posterior there is little order to exploit until a literature-shaped kernel has
re-shaped the geometry so the posterior concentrates in the descriptor
sub-space the claims flag. \LSK{} supplies that sharpened posterior, which is
why \LGA{}'s re-ordering pays off on the literature kernel but not on a generic
one --- the positive interaction quantified above. We read these effects off the
three-LLM mean so they reflect the method rather than any one model. The
interaction estimate is positive under each individual LLM, but its size varies:
under Qwen2.5-3B, adding \LGA{} to \LSK{} does not raise the outcome ($6.353$ to
$6.315$), and the positive estimate there reflects \LGA{} lowering the uniform
kernel more ($6.187$ to $6.081$).

\emph{The gate attenuates unsupported guidance and improves the mean outcome
in our experiments.} On the three-LLM mean, gating lifts the full method from
$6.433$ (ungated) to $6.547$ (gated). The lift is driven by the two stronger
base models --- Mistral-7B ($6.577\!\to\!6.804$) and Llama-3.1-8B
($6.356\!\to\!6.522$) --- while on the weakest, Qwen2.5-3B, the paired
gated$-$ungated difference is indistinguishable from zero ($\overline{\Delta}=-0.051$,
95\% bootstrap CI $[-0.574,+0.445]$, 2/6/2 win/tie/loss); averaging over the
three keeps the net effect positive without resting on any single model. Mechanistically, the gate
withdraws the acquisition bias when it disagrees with the labels so far,
reducing the \emph{acquisition} term to vanilla UCB; we do not claim this
guarantees a better optimisation trajectory --- the \LSK{} kernel still shapes
the GP posterior when the gate is closed --- but across the evaluated LLMs it
attenuates unsupported guidance and does not reduce the mean. This is what
makes the full gated \LGBO{} a reasonable default across LLMs rather than a
configuration that has to be re-tuned per model.

\emph{The adversarial verifier is near-neutral for optimisation; its role is
provenance, not performance.} We ablate the verifier directly by running the
full method with the adversarial-refutation stage removed (claims keep their
quote-grounded proposer confidence; the quote-grounding filter and
low-confidence screen still apply): the \emph{no-verifier} row of
Table~\ref{tab:ablation}. On the three-LLM mean it reaches $6.495$ versus the
full method's $6.547$; the two are identical on Llama-3.1-8B and Qwen2.5-3B and
differ only on Mistral-7B ($6.648$ vs $6.804$, paired $\overline{\Delta}=+0.156$,
95\% bootstrap CI $[+0.000,+0.468]$, never worse across the ten seeds).
So on these benchmarks removing verification leaves the optimisation outcome
essentially unchanged and never improves it --- so verification does not
materially reduce final optimisation performance here, but neither is it a
demonstrated performance driver (this ablation does not establish that the
verifier never rejects a scientifically useful claim, only that its net effect
on the final objective is negligible). This is
expected from the mechanism: on a descriptor-poor pool the trust multiplier already
holds the acquisition bias near zero and \LSK{} carries the gain through
sign-independent kernel weights, so there is little room for a change in
\emph{which} claims survive to move the top-found compound. We therefore do
not claim verification as a performance lever; its value is in \emph{what
enters the loop} --- every surviving claim is anchored to a verbatim corpus
quote and screened against disjoint evidence, so the knowledge the loop
consumes is auditable and guarded against fabricated chemistry, independent of
its effect on the final objective here.

\section{Discussion}\label{sec:discussion}

\paragraph{Literature as a fallible prior, data as its empirical check.}
A design choice runs through both integration points and is worth stating
plainly, because it is what makes grounding the loop in imperfect literature
safe. We treat each literature-derived claim as an \emph{informative but
fallible prior} and never ask the labels to be its only source of truth, nor
let a handful of labels overturn it. Published structure--property knowledge is
dependable about \emph{which} descriptors are worth attending to --- the same
axes recur across papers --- and it also carries a stated \emph{direction}; what
it is less dependable about is whether that direction governs the specific,
pool-specific target at hand, especially once a corpus curated around one
domain is read against another. \LGBO{} consumes the literature accordingly.
\LSK{} uses a verified claim to decide \emph{where} in descriptor space the
kernel should look more carefully, raising a weight; it does not ask the claim
for a numeric effect. \LGA{} takes the claim's descriptor \emph{and} its
direction to form a preferred partition of the candidates, and then lets the
labelled data, through the non-negative trust multiplier, decide \emph{whether} and
\emph{how strongly} to act on that preference --- attenuating or suppressing it
when the observations disagree, rather than inverting it on the basis of a
small-sample correlation. This bounds, though it does not eliminate, the harm
an off-target or domain-mismatched claim can do, in contrast to
LLM-as-surrogate or LLM-as-optimiser methods: such a claim may still perturb
the GP posterior through its contribution to the literature-shaped kernel
(which the acquisition gate does not undo --- when $\lambda_t{=}0$ the
\emph{acquisition} reduces to plain UCB but the kernel geometry is unchanged),
yet it can no longer steer candidate \emph{selection} unless the labels support
it. We do not claim this recovers the exact plain-BO trajectory; empirically,
the combined framework stays robust across the evaluated benchmarks. The
component
ablation (\S\ref{sec:ablations}) is the empirical signature of this division of
labour --- the kernel channel, which only ever re-weights attention, carries the
gain, while the acquisition channel, held to the data by the gate, contributes
most where the labels corroborate the literature and recedes where they do not.

\paragraph{The sample-efficiency regime is the point.}
The three benchmarks are chosen to live in the scarce-label regime
\LGBO{} targets, where a single label costs days to weeks of assay or
measurement time.
\LGBO{} runs under plain BO's label budget (\S\ref{sec:setup-method}) ---
exactly what the strongest competitors cannot offer: in our budget-matched
reimplementations (\S\ref{sec:modes}), Ramos and \BoChem{} help only on the
descriptor-poor PFAS and FreeSolv pools and degrade the optimiser on polymer.

\paragraph{Generality across chemistry/materials domains.}
Three observations support the cross-domain generality of the method.
First, the same kernel construction, claim pipeline, and gate work
across small-molecule toxicology, polymer materials science, and
solvation thermodynamics --- with no per-benchmark re-engineering.
Second, \LGBO{} reaches the top-found property value across all three
benchmarks despite large differences in absolute target ranges and in how
predictive the descriptors are --- from descriptor-poor (PFAS, FreeSolv)
to descriptor-rich (polymer), the regime spread quantified in
\S\ref{sec:descriptors}. Third, the machinery requires only a fingerprint
kernel and a handful of human-readable descriptors per benchmark ---
requirements abundant in chemistry and materials informatics.
The latent-space BO line of
work~\citep{boyar2024lca,boyar2024clasmo,boyar2024crystal,boyar2025llmfusion}
is methodologically orthogonal and could potentially compose with the
priors developed here.

\paragraph{The deterministic-seeding methodological point.}
Our deterministic-seeding mechanism for the local LLM
(\S\ref{sec:method-determinism}) makes each (init seed, mode)
configuration bit-reproducible, where a fresh per-call RNG would
otherwise give different trajectories on re-runs. We view this as a
prerequisite for honest, seed-level ablation of LLM-augmented BO,
independent of the specific method we propose.

\paragraph{Limitations and future work.}
Two design choices in the evaluated method are deliberately conservative
and mark the clearest openings for future work. First, retrieval is
\emph{fixed}: the query is issued once, so the top-5 chunks are the same
every round and only claim \emph{selection} adapts, via the warm-GP
residual signal (\S\ref{sec:literature-pipeline}). This keeps each round's
claim trace attributable to a single reproducible query, but means the
loop re-reads the same passages even as its own weak spots move. A natural
next step is to close the retrieval loop as well, along two complementary
routes: \emph{(i)} re-issue the query each round conditioned on loop state
(incumbent compounds, the explored region, the still-uncertain
descriptors), and \emph{(ii)} issue an extra, narrowly scoped query for
the descriptor with the largest per-axis residual, concentrating retrieval
where the surrogate is most confused. Both preserve \LGBO's defining
property --- the LLM never spends an oracle query --- and reuse the
quote-grounding and verification stages unchanged; only the query becomes
state-dependent. We leave a controlled evaluation of both routes to future
work. Second, the empirical trust multiplier is a binary-clip rule; a smoother
admission rule (e.g., a regression-coefficient $\lambda$ from
leave-one-out cross-validation on the labelled set) might extract more
value from borderline-aligned claims. Beyond these two, the same pipeline
could plausibly use larger LLMs, multiple LLM ensembles, or richer claim
schemas (numeric-magnitude predictions, conditional descriptor effects).
The corpus itself is also fixed in the evaluated method: it is assembled once
and frozen before optimisation (Appendix~\ref{app:corpus}). Constructing the
corpus automatically --- for example, with an LLM generating search queries
for a new target and a filtered retrieval step assembling a snapshot --- is a
natural extension for new domains, but it is not part of the pipeline evaluated
here, and its effect on optimisation would need to be validated separately.
We view our results as a strong baseline for these extensions rather than
the final word.

\section{Conclusions}\label{sec:conclusions}

We presented \LGBO, a closed-loop framework that makes a
retrieval-augmented LLM useful for Bayesian optimisation in the regime
where it is hardest to help: when labels are scarce and expensive, so
the query- and history-hungry assumptions of prior LLM-BO methods do
not hold. The key design choice is that the LLM acts as a
quote-grounded, adversarially-verified \emph{claim extractor} inside
the surrogate and acquisition rule, never as a proposer or oracle, so
\LGBO{} keeps exactly the label budget of plain BO. It reaches the
highest top-found property value on most of the benchmarks we study, across
three local LLMs (Mistral-7B, Llama-3.1-8B, Qwen2.5-3B). On the two pools where
the fingerprint surrogate is starved of signal, the gain over plain BO is
paired-significant on FreeSolv hydration free energy under all three LLMs and on
PFAS acute toxicity under Mistral-7B and Llama-3.1-8B; on polymer membrane
permeability, where every GP-based method already reaches the pool optimum, it
finishes level with plain BO. It is also the only
LLM-augmented strategy in our comparison that is never worse than plain BO on
any of the three domains.

Three lessons follow. First, \emph{where in the BO loop the literature
signal is applied matters as much as how strong it is}: injecting
claims into the kernel and the acquisition rule lets \LGBO{} add to the
fingerprint surrogate rather than replace it, which is why it succeeds
where LLM-as-surrogate and LLM-as-featuriser baselines reverse sign
across the regime boundary. Second, \emph{empirical validation of a
literature prior against the labelled set is not optional}: empirically
gating literature-derived acquisition preferences limits the influence of
unsupported claims and improves average optimisation performance across the
evaluated settings, without requiring additional oracle evaluations. Third,
\emph{how scientific knowledge is integrated matters, not only whether it is
used}: the controlled ablations suggest that literature-derived knowledge is
most useful when incorporated jointly into surrogate construction and
acquisition decisions. On PFAS, literature-guided acquisition helps on the
literature-shaped kernel but not on a generic descriptor kernel; this
complementarity is significant at the seed level for Mistral-7B and positive
but inconclusive for the two smaller models, and we have tested it on PFAS
only.

\section*{Conflicts of interest}
There are no conflicts to declare.

\section*{Use of large language models}
The authors disclose the use of large language models
(Mistral-7B-Instruct, Llama-3.1-8B, and Qwen2.5-3B, deployed locally via
Ollama) as a component of the proposed method itself; no LLMs were used
in writing the manuscript.

\bibliography{references}

\appendix

\section{Literature pipeline}\label{app:literature-pipeline}

\subsection{Scientific literature corpus}\label{app:corpus}

The retrieval corpus (\S\ref{sec:corpus}) is a single frozen snapshot of
approximately 2,400 scientific papers. It includes general materials science and
chemistry papers together with more than 100 papers on PFAS, more than 100
papers on polymers, and more than 100 papers addressing solvation, solvents and
solubility. The snapshot was fixed and indexed once, before the
reported optimisation runs, and the identical index is used for every benchmark, LLM and
seed; nothing is added, removed or re-weighted during or between campaigns. The
chunking, indexing and retrieval settings applied to it are given in
Appendix~\ref{app:rag-mechanics} and Table~\ref{tab:rag-constants}.

\subsection{Retrieval and verification mechanics}\label{app:rag-mechanics}

This section records the implementation details of the literature
pipeline that the body of \S\ref{sec:literature-pipeline} defers
to. None of the constants below are tuned per benchmark.
Table~\ref{tab:rag-constants} collects every constant in one place; the
paragraphs that follow explain the ones that need it.

\begin{table*}[h]
\centering
\caption{Fixed constants of the literature pipeline, none tuned per
benchmark.}
\label{tab:rag-constants}
\small
\begin{tabular}{@{}lll@{}}
\toprule
Stage & Constant & Value \\
\midrule
Chunking      & chunk size / overlap        & $\sim$800 / 200 tokens \\
Indexing      & dense embedding             & \texttt{nomic-embed-text} (768-d) \\
              & sparse index                & BM25 \\
Retrieval     & RRF constant $C$            & $60$ \\
              & chunks returned $k$         & $5$ \\
Proposer      & claims per round            & $\le 2$ \\
              & temperature                 & $0.1$ \\
Quote-ground  & Jaccard threshold $\theta$  & $0.6$ \\
              & min quote length            & $20$ chars \\
Verifier      & retrieval pool              & $\mathcal{K}\setminus\gamma$ (disjoint) \\
              & refutation multiplier $m^{-}$ & $0.4$ \\
              & clean-pass multiplier $m^{+}$ & $1.1$ \\
              & post-verification threshold $\tau$ & $0.3$ \\
\bottomrule
\end{tabular}
\end{table*}

\paragraph{The fixed retrieval query $q$.} Each benchmark uses a
single natural-language query, fixed before any BO round and held
constant across all rounds and seeds, that names the target property
and the structural axes of interest. All three queries are
reproduced verbatim below.

\begin{lstlisting}[style=jsonstyle,caption={Verbatim per-benchmark
retrieval queries $q$ (held constant across all rounds and seeds).},
label={lst:queries}]
PFAS:
  "Acute oral toxicity LD50 in rats: structure-activity
  relationship for fluorinated, halogenated, trifluoromethyl,
  and pesticide compounds. Effect of carbon chain length,
  fluorine count, functional groups (carboxylic acid, sulfonate),
  and substitution pattern on NeglogLD50 (neg-log mol/kg)."

Polymer:
  "CO2 permeability of dense polymer membranes: structure-property
  relationships for backbone rigidity and aromaticity, free volume
  from bulky / spiro substituents, fluorination effects (CF3
  groups, 6FDA), polyimide chemistry, polar heteroatom CO2
  affinity. Effect on experimental log10 permeability in
  (cc*cm)/(cm^2 * s * cmHg)."

FreeSolv:
  "Hydration free energy of small organic molecules in water:
  structure-property relationships for logP/lipophilicity, polar
  surface area, hydrogen-bond donors and acceptors, conformational
  flexibility (rotatable bonds), and aromaticity. Effect on
  experimental delta-G_hydration (kcal/mol)."
\end{lstlisting}

\paragraph{Corpus chunking and indexing.} The corpus is chunked and
indexed twice (Table~\ref{tab:rag-constants}): once into a sparse BM25
index~\citep{robertson2009bm25}, and once into a dense cosine index over a
locally-served \texttt{nomic-embed-text} embedding (via Ollama) backed by
FAISS. This is the same embedding model used by the \BoChem{}
baseline (\S\ref{sec:related}), so the retrieval stack and that
baseline share a single encoder.

\paragraph{Hybrid retrieval.} For a fixed per-benchmark query, each
chunk's BM25 rank and dense-cosine rank are fused by reciprocal-rank
fusion (RRF) and the top-$k$ fused chunks are
returned (constants in Table~\ref{tab:rag-constants}). The two ranking
signals catch different things --- lexical
BM25 matches exact compound names, functional groups, and assay
endpoints, while dense cosine catches paraphrase the lexical matcher
would miss (``acute oral toxicity'' vs ``rat $\mathrm{LD}_{50}$ in
mol/kg''); RRF is the standard way to combine the two without
calibrating their non-comparable score scales. The verifier
re-runs the same hybrid retriever, but on the chunk pool
$\mathcal{K}\setminus\gamma$ that excludes everything the proposer
cited.

\paragraph{Quote-grounding filter.} The filter rejects any proposer
claim whose evidence field $e$ does not satisfy
\begin{equation}
  |e|\geq 20\ \text{characters} \quad\text{and}\quad
  \max_{W}\,J\!\bigl(\mathrm{tok}(e),\,W\bigr)\,\geq\, \theta,\quad \theta=0.6,
\end{equation}
where $J$ is the token-Jaccard similarity, $W$ ranges over sliding
token windows of the cited chunks in $\gamma$ (window size
$\max(|\mathrm{tok}(e)|,4)$, stride 1), and tokens are alphanumeric
runs of length $\geq 2$, lowercased. This threshold $\theta$
(the quote-grounding step of the \textsc{LiteraturePipeline},
Algorithm~\ref{alg:method}) is
permissive enough to absorb PDF-extraction noise (missing hyphens,
broken ligatures, page-break artefacts) while still rejecting fluent
paraphrase the corpus does not literally contain. In practice the
filter discards roughly half of proposer outputs on a typical
round.

\paragraph{Verifier confidence update.} A clean pass (no
quote-grounded refutation found) raises the claim's confidence by a
multiplicative boost $m^{+}=1.1$; a successful refutation cuts it
sharply by $m^{-}=0.4$ (the $m^{+},m^{-}$ of the verifier step in
Algorithm~\ref{alg:method}), and claims finishing below the
post-verification threshold $\tau=0.3$ are discarded
(Table~\ref{tab:rag-constants}). The
asymmetry ($m^{-}$ far below $1$, $m^{+}$ only mildly above it) encodes
the prior that refutations are stronger evidence
than non-refutations. The framework
is robust to small perturbations of these constants because the kernel weight
rule of \S\ref{sec:lsk} already absorbs miscalibrations of $\kappa$.

\subsection{Worked example: rounds 0 and 1 of a PFAS run}
\label{app:worked_example}

This section traces \LGBO{} end-to-end on rounds 0 and 1 of one PFAS run.
The five compounds in the initial labelled set have
$\nlld$ labels $\{1.43,\,1.60,\,2.17,\,5.08,\,6.34\}$ and carbon counts
$\{8,\,8,\,13,\,26,\,33\}$; on the other five descriptors they are constant
(all have fluorine count $3$, none has a carboxylate or sulfonate, none is
perfluorinated, all are branched). The warm GP can therefore form a residual
signal only on \texttt{carbon\_count}, which is duly flagged to the proposer.

At round 0 the proposer emits two claims that survive quote-grounding and are
unrefuted by the verifier: \texttt{fluorine\_count} (\emph{increases toxicity},
post-verifier $\kappa=0.88$) and \texttt{carbon\_count} (\emph{safer},
$\kappa=0.77$), each copying a verbatim corpus sentence into its evidence field.
Once the round-0 batch is labelled and folded in, the warm-GP signal shifts and
the round-1 proposer lands on two fresh axes: \texttt{has\_carboxylic}
(\emph{safer}, $\kappa=0.88$) and \texttt{is\_perfluorinated} (\emph{more\_toxic},
$\kappa=0.77$), again quote-grounded and unrefuted.

After rounds 0 and 1, the cumulative descriptor-weight vector
$w_t$ populated via Eq.~\ref{eq:axis-weights} (each entry
$w_\mathrm{base}+\kappa = 0.1+\kappa$ for a claimed descriptor, and
$w_\mathrm{base}=0.1$ otherwise) is
\[
  w \;=\; (\,0.87,\;0.98,\;0.98,\;0.10,\;0.87,\;0.10\,)
\]
in descriptor order \texttt{(carbon\_count, fluorine\_count,
has\_carboxylic, has\_sulfonate, is\_perfluorinated, is\_branched)}.
Feeding this $w$ into the hybrid kernel (Eq.~\ref{eq:hybrid-kernel})
strongly penalises kernel distance along the four claimed descriptors
(carbon, fluorine, carboxylate, perfluorinated) and leaves it essentially
flat on the other two --- the pattern Figure~\ref{fig:lsk-diagram} traces.
The two round-1 claims induce partitions on \texttt{has\_carboxylic} and
\texttt{is\_perfluorinated}; the claim-consistency score $\rho_C$ that \LGA{}
consumes on round 1 (Eq.~\ref{eq:wucb}) therefore has magnitude $1$ for
candidates on the same side of both partitions, $0$ on neither, and
$(0.88-0.77)/(0.88+0.77)\approx 0.07$ where the two partitions disagree. Which
way this moves acquisition, and how far, is then set by the data-estimated
multiplier $\lambda_t$ of Eq.~\ref{eq:gate}, not by the partitions themselves.

\section{Method details}\label{app:method-details}

\subsection{LSK axis-weight rule}\label{app:lsk-weights}

The body of \S\ref{sec:lsk} describes the per-axis weight vector
$w_t$ in plain English: a small baseline weight on every
descriptor, plus a bump on each descriptor a surviving claim has
named, sized by the strongest confidence among those claims. This
section records the precise formula and the design choices behind
it.

For descriptor $\mathcal{A}_j$ at round $t$, the axis weight is
\begin{equation}
    w_j \;=\; w_\mathrm{base} +
    \max\!\Big(\bigl\{\kappa_c:\,c\in\mathcal{C}_t,\,a_c=\mathcal{A}_j
    \bigr\}\cup\{0\}\Big),
    \label{eq:axis-weights}
\end{equation}
with floor $w_\mathrm{base}=0.1$. The empty-set convention
$\{\,\cdot\,\}\cup\{0\}$ handles descriptors no claim has named:
the max over an empty set of confidences plus zero is zero, so
$w_j=w_\mathrm{base}$ for such descriptors. Confidences
$\kappa_c\in[0,1]$ are post-verification and already absorb any
adversarial discount.

\paragraph{Why $w_\mathrm{base}>0$.} A floor on the weight prevents
unflagged descriptors from being completely ignored by the kernel.
This matters when the literature pipeline emits no claims on a
given round (rare but not impossible, particularly early in a run
when the labelled set is too small for the residual signal to
sharpen the proposer's prompt) and when the corpus systematically
under-discusses a descriptor that nonetheless carries signal in the
data. With $w_\mathrm{base}=0.1$, the kernel still distinguishes
molecules along that descriptor, just weakly.

\paragraph{Why max instead of sum.} Two corpus passages stating the
same thing about a descriptor are usually not independent
evidence: one paper often re-cites another, reviews and primary
articles share authors, and a single experimental finding can
propagate into many downstream chunks. Summing $\kappa_c$ over
multiple claims on the same descriptor would over-weight whichever
descriptor the literature happens to repeat itself on, regardless
of whether the underlying experimental support is genuinely
independent. Taking the max captures the conceptually correct
quantity --- ``what is the highest confidence anyone has expressed
about this descriptor, given the corpus we have?'' --- and is
robust to corpus duplication. We do not attempt to estimate
inter-claim independence directly because the corpus does not
carry the citation graph at the chunk level.

\paragraph{Range of $w_j$.} With $w_\mathrm{base}=0.1$ and
$\kappa_c\in[0,1]$, $w_j$ lies in $[0.1, 1.1]$. The eleven-fold
ratio between the most and least confident descriptors is enough
for the axis kernel to noticeably stretch along claimed
descriptors without saturating the RBF (since the descriptor
vector is $z$-scored, the per-axis squared distance is $O(1)$).

\subsection{The 20-descriptor PFAS registry}\label{app:registry}

Table~\ref{tab:registry} lists the fixed $20$-descriptor PFAS registry the
in-loop LLM selects from in the closed-loop experiment of
\S\ref{sec:closed-loop-descriptors}.

\begin{table*}[h]
\centering
\small
\caption{The fixed $20$-descriptor PFAS registry the in-loop LLM selects
from in the closed-loop experiment (\S\ref{sec:closed-loop-descriptors}).
The first six are the canonical hand-authored axes of
Table~\ref{tab:descriptors}; the remaining fourteen are further chemically
motivated, RDKit-computable PFAS features. The LLM picks six by name from
this list (it cannot invent uncomputable axes); everything downstream is
unchanged.}
\label{tab:registry}
\begin{tabular}{@{}l l p{0.52\linewidth}@{}}
\toprule
Descriptor & Type & Meaning \\
\midrule
\multicolumn{3}{@{}l}{\emph{Canonical six (hand-authored, Table~\ref{tab:descriptors})}}\\
\texttt{carbon\_count} & numeric & total carbon atoms (size / chain-length proxy) \\
\texttt{fluorine\_count} & numeric & total fluorine atoms (degree of fluorination) \\
\texttt{has\_carboxylic} & boolean & carboxylic-acid/carboxylate head-group \\
\texttt{has\_sulfonate} & boolean & sulfonic-acid/sulfonate head-group \\
\texttt{is\_perfluorinated} & boolean & heavily fluorinated skeleton (F/C $\geq 1.8$) \\
\texttt{is\_branched} & boolean & a carbon with $>2$ heavy-atom connections \\
\addlinespace
\multicolumn{3}{@{}l}{\emph{Fourteen further registry descriptors}}\\
\texttt{fluorine\_carbon\_ratio} & numeric & F-to-C atom ratio (fluorination density) \\
\texttt{longest\_fluorinated\_chain} & numeric & longest run of consecutive F-bearing carbons \\
\texttt{cf2\_count} & numeric & number of CF$_2$ (difluoromethylene) groups \\
\texttt{cf3\_count} & numeric & number of CF$_3$ (trifluoromethyl) terminal groups \\
\texttt{chlorine\_count} & numeric & number of chlorine atoms \\
\texttt{total\_halogen\_count} & numeric & total halogen atoms (F+Cl+Br+I) \\
\texttt{oxygen\_count} & numeric & number of oxygen atoms (polarity proxy) \\
\texttt{ether\_oxygen\_count} & numeric & number of ether C--O--C linkages \\
\texttt{has\_sulfonamide} & boolean & sulfonamide group ($-$SO$_2$N$<$), FOSA/FASA precursors \\
\texttt{has\_ether\_linkage} & boolean & at least one ether linkage (GenX-type motif) \\
\texttt{has\_ketone} & boolean & a ketone carbonyl \\
\texttt{has\_amide} & boolean & an amide bond \\
\texttt{hydrogen\_count} & numeric & number of hydrogens (H-substitution vs.\ full fluorination) \\
\texttt{heavy\_atom\_count} & numeric & number of heavy (non-H) atoms (molecular size) \\
\bottomrule
\end{tabular}
\end{table*}

\subsection{Deterministic LLM seeding}\label{sec:method-determinism}

A subtle but essential prerequisite for honest ablation is that
the LLM-in-the-loop pipeline be bit-reproducible across runs.
Local LLM servers sample with a fresh RNG at each call by default,
even at low temperature, so re-running the same BO seed against
the same corpus produces different per-seed final property values each
time --- on PFAS the swing reaches up to $1.5\,\nlld$ between
runs, the kind of variability that silently undermines benchmark
comparisons~\citep{henderson2018deep}. We seed the Ollama LLM
server's per-call sampler deterministically with an integer
encoding of the BO state,
\begin{equation}
  \mathrm{seed}_\mathrm{LLM}(s,\,r,\,c) \;=\; s\cdot 10^{6}
  + r\cdot 10^{3} + c,
\end{equation}
where $s$ is the BO init seed, $r$ is the BO round, and $c$ is
the call index within that round. Each LLM call passes this seed
explicitly. With it, two consecutive runs of the same
configuration produce byte-identical metric CSVs and trace
JSONLs.

\section{Supporting analyses}\label{app:supporting}

\subsection{Baseline diagnostics: why the baselines behave as they do}\label{app:liu-agreement}

This section substantiates the two claims in \S\ref{sec:results-main}:
that the Liu re-ranker predominantly
reproduces the surrogate's choice, and that the Ciss\'e LLM-only
loop reverts to something close to random search through the LLM's
preferred chemistry.

\subsubsection{Liu agreement rate with the UCB shortlist}

We instrumented the Liu re-ranking step to log, each round, the
absolute pool indices of (i) the GP's UCB top-$1$ candidate and
(ii) the LLM's first returned index, over a diagnostic chain of
three seeds $\times$ 15 rounds ($45$ rounds per benchmark).
Table~\ref{tab:liu-agreement} reports how often the two coincide.
The LLM returns UCB's own top candidate in the large majority of
rounds on both benchmarks; agreement on the \emph{full} batch
of two is lower only because the second index sometimes differs ---
but by construction both returned indices lie inside UCB's
top-$N{=}20$ shortlist, so the disagreement cannot move the
selection outside what the surrogate had already proposed. This is
the empirical basis for the claim that re-ranking ``predominantly
reproduces the surrogate's choice and has little room to either
help or hurt.''

\begin{table}[h]
\centering
\caption{Liu re-ranker agreement with the underlying UCB ranking
(3 seeds $\times$ 15 rounds $=45$ rounds per benchmark). ``Top-1''
= LLM's first pick equals UCB's first pick; ``Batch set'' = the two
indices the LLM returns equal UCB's top-2 set.}
\label{tab:liu-agreement}
\small
\begin{tabular}{@{}lrr@{}}
\toprule
Benchmark & Top-1 agreement & Batch-set agreement \\
\midrule
PFAS     & $96\%$ (43/45) & $64\%$ (29/45) \\
Polymer  & $87\%$ (39/45) & $62\%$ (28/45) \\
\bottomrule
\end{tabular}
\end{table}

\subsubsection{Ciss\'e vs.\ a no-LLM random-subset control}

To test whether the Ciss\'e loop's picks carry LLM signal beyond
the random $50$-candidate subset it is shown each round, we ran a
\texttt{random\_subset} control: the same harness, the same
deterministic per-(seed, round) subset, but the pick is drawn
uniformly from the subset with no LLM call. On the PFAS and polymer
diagnostic benchmarks alike, the Ciss\'e mean is indistinguishable from
this no-LLM control. On polymer the LLM-driven loop is
in fact numerically \emph{worse} than uniform random selection through
the same subset. The LLM's contribution, once
the GP is removed, is not a better-than-random ordering of the
candidates it is shown --- it concentrates on a preferred slice of
chemistry without improving on chance within it.

\paragraph{Robustness to subset size.}
The $50$-candidate subset is a context-window constraint, not a
design choice; a reviewer might worry it cripples the LLM-only
loop's ``full-pool'' framing. This subset-size ablation is a
self-contained robustness check run on a separate set of 10 seeds from
the headline runs (it does not feed the headline numbers, so the absolute
values here differ slightly from the Ciss\'e polymer result reported in
Table~\ref{tab:results}). On those seeds,
re-running Ciss\'e on polymer with a doubled subset of $100$
candidates leaves the result essentially
unchanged relative to the matched subset-$50$ run on the same seeds.
The $50$-candidate window is not the
bottleneck.

\subsection{Paired seed-level statistics}\label{app:paired}

Table~\ref{tab:paired-bootstrap} reports the full paired comparison of \LGBO{}
against each baseline, for every benchmark and in-loop LLM, summarised in
\S\ref{sec:results-main}. Because every method is run on the same ten init
seeds, the per-seed differences $\Delta_s$ are paired, and we characterise them
with a mean, a 95\% percentile bootstrap confidence interval ($10^4$ resamples
of the paired differences), and a win/tie/loss count rather than by comparing
standard errors. A CI excluding zero (marked $^{\ast}$) is the inferential
claim; the win/tie/loss count conveys consistency across seeds. The analysis
uses only the shared ten-seed window and no additional runs.

\onecolumn
\input{v7_tables/paired_bootstrap.tex}
\twocolumn

Table~\ref{tab:interaction} reports the PFAS LSK$\times$\LGA{} factorial from
\S\ref{sec:ablations}: the paired gap between the full method and the
uniform-kernel$+$\LGA{} control, and the paired difference-in-differences
$\Delta_{\mathrm{int}}$ that tests whether \LGA{} helps more on the
literature-shaped kernel than on the uniform one. The interaction is positive
under all three LLMs and its CI excludes zero on Mistral-7B, consistent with
the mechanism argued in \S\ref{sec:ablations}: literature acquisition pays off
once (and largely only once) \LSK{} has concentrated the posterior on the
literature-flagged descriptors.

{\renewenvironment{table}[1][]{\begin{table*}}{\end{table*}}%
\input{v7_tables/interaction_bootstrap.tex}}

\end{document}

%% file: v7_tables/main_combined.tex
\begin{table*}[t]
\centering
\caption{Top-found property value across the three benchmarks (mean $\pm$ SE of \texttt{best\_observed\_y} at round 14; higher is better). Each LLM-augmented method is reported per chat LLM as its own row (e.g.\ \LGBO{} (Mistral)), followed by an italic \emph{Mean (3 LLMs)} row that averages its three LLM rows. We base comparisons on this mean: the model-independent references (\emph{Random}, \emph{BO (off)}, \BoChem{}) have no LLM to vary, so averaging each LLM-dependent method over Mistral-7B, Llama-3.1-8B and Qwen2.5-3B summarises its performance across the evaluated local LLMs rather than a single model--benchmark pairing (a descriptive summary, not a claim that model choice is eliminated). \emph{Random} and \emph{BO (off)} use no LLM; \emph{\BoChem} uses a fixed \texttt{nomic-embed-text} embedder --- these three are shared across LLMs and shown once. Pool best: PFAS $7.118$, polymer $-5.328$, FreeSolv $25.470$. On the \emph{Mean (3 LLMs)} rows \LGBO{} is best on every benchmark (\textbf{bold}).}
\label{tab:results}
\small
\begin{tabular}{@{}l ccc@{}}
\toprule
Method (LLM) & PFAS & Polymer & FreeSolv \\
\midrule
\multicolumn{4}{@{}l}{\emph{Shared references (no LLM)}} \\
Random selection & 5.933 $\pm$ 0.233 & -5.494 $\pm$ 0.072 & 12.414 $\pm$ 1.190 \\
BO baseline (off) & 5.958 $\pm$ 0.178 & -5.352 $\pm$ 0.016 & 17.258 $\pm$ 1.202 \\
\BoChem~\citep{rankovic2023bochemian} & 6.258 $\pm$ 0.227 & -5.517 $\pm$ 0.053 & 16.516 $\pm$ 1.840 \\
\midrule
Ramos et al.~\citep{ramos2023bayesian} (Mistral-7B) & 6.454 $\pm$ 0.213 & -5.737 $\pm$ 0.149 & 13.188 $\pm$ 1.323 \\
Ramos et al.~\citep{ramos2023bayesian} (Llama-3.1-8B) & 6.053 $\pm$ 0.292 & -5.803 $\pm$ 0.138 & 17.416 $\pm$ 1.709 \\
Ramos et al.~\citep{ramos2023bayesian} (Qwen2.5-3B) & 5.742 $\pm$ 0.256 & -5.735 $\pm$ 0.140 & 15.749 $\pm$ 1.695 \\
\quad\emph{Mean (3 LLMs)} & \emph{6.083} & \emph{-5.758} & \emph{15.451} \\
\addlinespace[2pt]
Ciss\'e et al.~\citep{cisse2024large} (Mistral-7B) & 5.982 $\pm$ 0.287 & -5.939 $\pm$ 0.154 & 13.281 $\pm$ 0.943 \\
Ciss\'e et al.~\citep{cisse2024large} (Llama-3.1-8B) & 5.734 $\pm$ 0.263 & -6.160 $\pm$ 0.129 & 13.692 $\pm$ 0.597 \\
Ciss\'e et al.~\citep{cisse2024large} (Qwen2.5-3B) & 5.843 $\pm$ 0.315 & -5.494 $\pm$ 0.096 & 12.935 $\pm$ 1.073 \\
\quad\emph{Mean (3 LLMs)} & \emph{5.853} & \emph{-5.864} & \emph{13.303} \\
\addlinespace[2pt]
Liu et al.~\citep{liu2024llm} (Mistral-7B) & 5.872 $\pm$ 0.232 & -5.431 $\pm$ 0.085 & 17.639 $\pm$ 1.461 \\
Liu et al.~\citep{liu2024llm} (Llama-3.1-8B) & 6.091 $\pm$ 0.153 & -5.363 $\pm$ 0.013 & 19.523 $\pm$ 1.528 \\
Liu et al.~\citep{liu2024llm} (Qwen2.5-3B) & 6.001 $\pm$ 0.228 & -5.365 $\pm$ 0.015 & 18.581 $\pm$ 1.347 \\
\quad\emph{Mean (3 LLMs)} & \emph{5.988} & \emph{-5.386} & \emph{18.581} \\
\addlinespace[2pt]
\textbf{\LGBO{} (Mistral-7B)} & 6.804 $\pm$ 0.208 & -5.344 $\pm$ 0.004 & 23.440 $\pm$ 0.930 \\
\textbf{\LGBO{} (Llama-3.1-8B)} & 6.522 $\pm$ 0.252 & -5.347 $\pm$ 0.004 & 24.795 $\pm$ 0.675 \\
\textbf{\LGBO{} (Qwen2.5-3B)} & 6.315 $\pm$ 0.244 & -5.339 $\pm$ 0.004 & 24.120 $\pm$ 0.900 \\
\textbf{\quad\LGBO{} Mean (3 LLMs)} & \textbf{6.547} & \textbf{-5.343} & \textbf{24.118} \\
\bottomrule
\end{tabular}
\end{table*}

%% file: v7_tables/ablation.tex
\begin{table}[t]
\centering
\caption{Ablation on PFAS, against the full baseline field (mean $\pm$ SE of top-found property value \texttt{best\_observed\_y} at round 14; higher is better; pool best $7.118$). The three left columns are the in-loop LLMs; the \textbf{Mean} column averages a method over the three LLMs. Because the no-LLM references (\emph{BO baseline}, \emph{lsk-ard}, \emph{lsk-uniform}, \BoChem{}) have no model to vary, we base comparisons on this \textbf{Mean} column: averaging over Mistral-7B, Llama-3.1-8B and Qwen2.5-3B summarises performance across the evaluated local LLMs and puts the LLM-dependent methods on a comparable footing with the model-independent baselines (a descriptive summary, not a claim that model choice is eliminated). \emph{lsk-ard} is a no-LLM data-driven control and \emph{lsk-uniform} a no-LLM matched control (the same hybrid kernel with equal, literature-free per-axis weights, $w_j{=}w_\mathrm{base}{=}0.1$ for all $j$); both, with \BoChem{}, have no in-loop LLM to vary and are each a single run shared across the LLM columns; every other row is run for all three LLMs on the same ten seeds. \LGA{} is the acquisition-only variant (literature acquisition on the plain Tanimoto kernel); \emph{uniform-kernel $+$ \LGA} keeps the full gated literature acquisition but pins the hybrid kernel to the uniform floor weights, so the literature acts only through acquisition and not through kernel weighting; \emph{ungated} disables the empirical trust multiplier; \emph{no verifier} runs the full method but skips the adversarial verification stage (claims keep the proposer's quote-grounded confidence); the full gated \LGBO{} is the last row. In the \textbf{Mean} column the best value is in \textbf{bold} and the second-best \underline{underlined}; averaged over the three LLMs, \LGBO{} is best and clears every no-LLM control.}
\label{tab:ablation}
\small
\setlength{\tabcolsep}{5pt}
\begin{tabular}{@{}l ccc c@{}}
\toprule
Variant & \multicolumn{3}{c}{In-loop LLM} & Mean \\
\cmidrule(lr){2-4}
 & Mistral-7B & Llama-3.1-8B & Qwen2.5-3B & (3 LLMs) \\
\midrule
\multicolumn{5}{@{}l}{\emph{Shared references (no in-loop LLM)}} \\
BO baseline (off)        & \multicolumn{3}{c}{---} & $5.958$ \\
lsk-ard (data-driven)    & \multicolumn{3}{c}{---} & $6.019$ \\
lsk-uniform (uniform)    & \multicolumn{3}{c}{---} & $6.187$ \\
\BoChem~\citep{rankovic2023bochemian} & \multicolumn{3}{c}{---} & $6.258$ \\
\midrule
\multicolumn{5}{@{}l}{\emph{Prior-work LLM baselines}} \\
Ramos et al.~\citep{ramos2023bayesian}   & 6.454 & 6.053 & 5.742 & 6.083 \\
Ciss\'e et al.~\citep{cisse2024large}    & 5.982 & 5.734 & 5.843 & 5.853 \\
Liu et al.~\citep{liu2024llm}            & 5.872 & 6.091 & 6.001 & 5.988 \\
\midrule
\multicolumn{5}{@{}l}{\emph{\LGBO{} (ours)}} \\
\LGA{} (acquisition only)       & 5.971 & 5.862 & 5.849 & 5.894 \\
uniform-kernel $+$ \LGA{}       & 6.293 & 6.154 & 6.081 & 6.176 \\
\LGBO{} (ungated)               & 6.577 & 6.356 & 6.366 & \underline{6.433} \\
\LGBO{} (no verifier)           & 6.648 & 6.522 & 6.315 & 6.495 \\
\textbf{\LGBO{} (full)}         & 6.804 & 6.522 & 6.315 & \textbf{6.547} \\
\bottomrule
\end{tabular}
\end{table}

%% file: v7_tables/paired_bootstrap.tex
\small
\setlength{\tabcolsep}{4pt}
\begin{longtable}{@{}ll c r l c@{}}
\caption{Paired seed-level comparison of \LGBO{} against each baseline, per benchmark and in-loop LLM. For the shared init seeds $s=43\ldots52$, $\Delta_s=y^{*}_{\LGBO,s}-y^{*}_{\mathrm{base},s}$ on the final-round top-found value; we report the mean paired $\Delta$, a 95\% percentile bootstrap CI ($10^4$ resamples of the paired differences), and the win/tie/loss count over the $n$ seeds (the $n$ column; $n{=}10$ except where a baseline run is unavailable for a seed). $^{\ast}$ marks a CI that excludes zero, i.e.\ a significant \emph{improvement} of \LGBO{} at the nominal 95\% level, decided on the full-precision bounds; a CI containing zero is \emph{inconclusive}, not evidence of equivalence. \LGBO{} versus the \emph{BO baseline} on each benchmark is our pre-specified primary comparison; the remaining rows are exploratory and the intervals are nominal (uncorrected for the multiplicity of baselines). Positive $\Delta$ favours \LGBO{}.}\label{tab:paired-bootstrap}\\
\toprule
Benchmark & LLM $\times$ baseline & $n$ & $\overline{\Delta}$ & 95\% CI & W/T/L \\
\midrule
\endfirsthead
\multicolumn{6}{@{}l}{\small\itshape Table~\ref{tab:paired-bootstrap} continued} \\
\toprule
Benchmark & LLM $\times$ baseline & $n$ & $\overline{\Delta}$ & 95\% CI & W/T/L \\
\midrule
\endhead
\midrule \multicolumn{6}{r@{}}{\small\itshape continued on next page} \\
\endfoot
\bottomrule
\endlastfoot
PFAS & Mistral $\times$ BO baseline & 10 & +0.846$^{\ast}$ & [+0.362, +1.309] & 7/2/1 \\
 & Mistral $\times$ Random & 10 & +0.872$^{\ast}$ & [+0.190, +1.450] & 8/1/1 \\
 & Mistral $\times$ BoChemian & 10 & +0.547 & [-0.204, +1.221] & 7/1/2 \\
 & Mistral $\times$ Ramos & 10 & +0.350 & [-0.193, +0.841] & 7/2/1 \\
 & Mistral $\times$ Cisse & 10 & +0.822$^{\ast}$ & [+0.107, +1.453] & 8/1/1 \\
 & Mistral $\times$ Liu & 10 & +0.932$^{\ast}$ & [+0.367, +1.496] & 6/3/1 \\
 & Llama-3.1-8B $\times$ BO baseline & 10 & +0.563$^{\ast}$ & [+0.108, +1.046] & 5/3/2 \\
 & Llama-3.1-8B $\times$ Random & 10 & +0.589 & [-0.148, +1.253] & 7/1/2 \\
 & Llama-3.1-8B $\times$ BoChemian & 10 & +0.264 & [-0.490, +0.969] & 6/1/3 \\
 & Llama-3.1-8B $\times$ Ramos & 10 & +0.469$^{\ast}$ & [+0.014, +0.922] & 6/3/1 \\
 & Llama-3.1-8B $\times$ Cisse & 10 & +0.788$^{\ast}$ & [+0.351, +1.257] & 8/2/0 \\
 & Llama-3.1-8B $\times$ Liu & 10 & +0.430 & [-0.126, +0.992] & 5/2/3 \\
 & Qwen2.5-3B $\times$ BO baseline & 10 & +0.357 & [-0.167, +0.923] & 4/3/3 \\
 & Qwen2.5-3B $\times$ Random & 10 & +0.383 & [-0.213, +0.984] & 5/2/3 \\
 & Qwen2.5-3B $\times$ BoChemian & 10 & +0.058 & [-0.409, +0.474] & 5/3/2 \\
 & Qwen2.5-3B $\times$ Ramos & 10 & +0.573$^{\ast}$ & [+0.267, +0.915] & 8/2/0 \\
 & Qwen2.5-3B $\times$ Cisse & 10 & +0.472 & [-0.318, +1.257] & 6/2/2 \\
 & Qwen2.5-3B $\times$ Liu & 10 & +0.314 & [-0.255, +0.879] & 5/1/4 \\
\midrule
Polymer & Mistral $\times$ BO baseline & 10 & +0.009 & [-0.011, +0.039] & 1/7/2 \\
 & Mistral $\times$ Random & 10 & +0.150$^{\ast}$ & [+0.032, +0.295] & 6/4/0 \\
 & Mistral $\times$ BoChemian & 10 & +0.173$^{\ast}$ & [+0.082, +0.268] & 7/3/0 \\
 & Mistral $\times$ Ramos & 10 & +0.393$^{\ast}$ & [+0.126, +0.675] & 7/3/0 \\
 & Mistral $\times$ Cisse & 10 & +0.595$^{\ast}$ & [+0.313, +0.872] & 8/2/0 \\
 & Mistral $\times$ Liu & 10 & +0.087 & [+0.0000, +0.2557] & 2/8/0 \\
 & Llama-3.1-8B $\times$ BO baseline & 10 & +0.006 & [-0.016, +0.039] & 1/6/3 \\
 & Llama-3.1-8B $\times$ Random & 10 & +0.147$^{\ast}$ & [+0.032, +0.293] & 6/4/0 \\
 & Llama-3.1-8B $\times$ BoChemian & 10 & +0.170$^{\ast}$ & [+0.071, +0.268] & 6/4/0 \\
 & Llama-3.1-8B $\times$ Ramos & 10 & +0.457$^{\ast}$ & [+0.211, +0.722] & 9/1/0 \\
 & Llama-3.1-8B $\times$ Cisse & 10 & +0.813$^{\ast}$ & [+0.560, +1.033] & 9/1/0 \\
 & Llama-3.1-8B $\times$ Liu & 10 & +0.016 & [+0.0000, +0.0396] & 3/7/0 \\
 & Qwen2.5-3B $\times$ BO baseline & 10 & +0.014 & [+0.0000, +0.0417] & 1/9/0 \\
 & Qwen2.5-3B $\times$ Random & 10 & +0.155$^{\ast}$ & [+0.038, +0.305] & 6/4/0 \\
 & Qwen2.5-3B $\times$ BoChemian & 10 & +0.178$^{\ast}$ & [+0.086, +0.271] & 8/2/0 \\
 & Qwen2.5-3B $\times$ Ramos & 10 & +0.396$^{\ast}$ & [+0.144, +0.668] & 7/3/0 \\
 & Qwen2.5-3B $\times$ Cisse & 10 & +0.156$^{\ast}$ & [+0.017, +0.359] & 7/3/0 \\
 & Qwen2.5-3B $\times$ Liu & 10 & +0.027$^{\ast}$ & [+0.004, +0.061] & 4/6/0 \\
\midrule
FreeSolv & Mistral $\times$ BO baseline & 10 & +6.182$^{\ast}$ & [+3.124, +9.071] & 8/1/1 \\
 & Mistral $\times$ Random & 10 & +11.026$^{\ast}$ & [+7.953, +13.715] & 9/1/0 \\
 & Mistral $\times$ BoChemian & 10 & +6.924$^{\ast}$ & [+2.624, +10.636] & 8/1/1 \\
 & Mistral $\times$ Ramos & 10 & +10.252$^{\ast}$ & [+6.841, +13.358] & 10/0/0 \\
 & Mistral $\times$ Cisse & 10 & +10.159$^{\ast}$ & [+6.958, +13.072] & 10/0/0 \\
 & Mistral $\times$ Liu & 10 & +5.801$^{\ast}$ & [+1.992, +9.222] & 8/1/1 \\
 & Llama-3.1-8B $\times$ BO baseline & 10 & +7.537$^{\ast}$ & [+4.910, +10.164] & 9/1/0 \\
 & Llama-3.1-8B $\times$ Random & 10 & +12.381$^{\ast}$ & [+9.871, +14.527] & 10/0/0 \\
 & Llama-3.1-8B $\times$ BoChemian & 10 & +8.279$^{\ast}$ & [+4.645, +11.884] & 8/2/0 \\
 & Llama-3.1-8B $\times$ Ramos & 10 & +7.379$^{\ast}$ & [+4.633, +10.058] & 8/2/0 \\
 & Llama-3.1-8B $\times$ Cisse & 10 & +11.103$^{\ast}$ & [+9.248, +12.698] & 10/0/0 \\
 & Llama-3.1-8B $\times$ Liu & 10 & +5.272$^{\ast}$ & [+1.446, +8.615] & 7/2/1 \\
 & Qwen2.5-3B $\times$ BO baseline & 10 & +6.862$^{\ast}$ & [+3.257, +10.056] & 8/1/1 \\
 & Qwen2.5-3B $\times$ Random & 10 & +11.706$^{\ast}$ & [+8.028, +14.576] & 9/0/1 \\
 & Qwen2.5-3B $\times$ BoChemian & 10 & +7.604$^{\ast}$ & [+3.424, +11.050] & 8/1/1 \\
 & Qwen2.5-3B $\times$ Ramos & 10 & +8.371$^{\ast}$ & [+4.310, +11.828] & 8/1/1 \\
 & Qwen2.5-3B $\times$ Cisse & 10 & +11.185$^{\ast}$ & [+7.969, +14.046] & 10/0/0 \\
 & Qwen2.5-3B $\times$ Liu & 10 & +5.539$^{\ast}$ & [+3.151, +7.791] & 8/2/0 \\
\end{longtable}

%% file: v7_tables/interaction_bootstrap.tex
\begin{table}[t]
\centering
\small
\caption{PFAS LSK$\times$\LGA{} factorial, paired over the shared seeds $s=43\ldots52$. \emph{\LGBO{} $-$ (uniform$+$\LGA)} is the paired gap between the full method and the uniform-kernel$+$\LGA{} control; \emph{Interaction} is the difference-in-differences $\Delta_{\mathrm{int},s}=(y^{*}_{\LSK+\LGA,s}-y^{*}_{\LSK,s})-(y^{*}_{\mathrm{Unif}+\LGA,s}-y^{*}_{\mathrm{Unif},s})$, which tests whether \LGA{} helps more on the literature-shaped kernel than on the uniform one. 95\% percentile bootstrap CIs ($10^4$ resamples); $^{\ast}$ marks a CI excluding zero.}
\label{tab:interaction}
\begin{tabular}{@{}l c r l r l@{}}
\toprule
LLM & $n$ & \multicolumn{2}{c}{\LGBO{} $-$ (uniform$+$\LGA)} & \multicolumn{2}{c}{Interaction $\Delta_{\mathrm{int}}$} \\
\cmidrule(lr){3-4}\cmidrule(lr){5-6}
 & & $\overline{\Delta}$ & 95\% CI & $\overline{\Delta}$ & 95\% CI \\
\midrule
Mistral & 10 & +0.511$^{\ast}$ & [+0.134, +0.974] & +0.437$^{\ast}$ & [+0.101, +0.874] \\
Llama-3.1-8B & 10 & +0.367 & [+0.000, +0.855] & +0.362 & [-0.118, +0.890] \\
Qwen2.5-3B & 10 & +0.234$^{\ast}$ & [+0.018, +0.523] & +0.068 & [-0.440, +0.639] \\
\bottomrule
\end{tabular}
\end{table}